\pdfoutput=1

\documentclass{article}

\usepackage[utf8]{inputenc}
\usepackage[T1]{fontenc}
\usepackage{microtype}
\usepackage{graphicx}
\usepackage{subcaption}
\usepackage{booktabs}
\usepackage{xurl}
\usepackage{hyperref}

\usepackage[preprint]{icml2027}

\usepackage{amsmath}
\usepackage{amssymb}
\usepackage{mathtools}
\usepackage{amsthm}

\usepackage{multirow}
\usepackage{array}
\usepackage{siunitx}
\usepackage{flafter}
\usepackage{dblfloatfix}
\usepackage{float}
\usepackage{placeins}

\usepackage{enumitem}
\usepackage{colortbl}
\usepackage[skins,breakable,listings]{tcolorbox}
\usepackage{etoolbox}
\AtBeginEnvironment{thebibliography}{\catcode`\$=12\relax}

\definecolor{CVTableRule}{HTML}{1B2328}
\definecolor{CVPromptBack}{HTML}{F7F9F8}
\definecolor{CVPromptTitle}{HTML}{E4EFED}
\definecolor{CVPromptRule}{HTML}{66777A}

\definecolor{CVBarInk}{HTML}{0B7285}
\definecolor{CVHeatLo}{HTML}{FFFFFF}
\definecolor{CVHeatHi}{HTML}{5B6169}
\colorlet{CVIdentity}{CVHeatHi!12}
\definecolor{CVBandTint}{HTML}{F2F2F0}
\definecolor{CVTableHead}{HTML}{F4F4F2}

\newcommand{\heatcell}[3]{%
  \cellcolor{CVHeatHi!\fpeval{round(3+17*min(max((#3-#1)/#2,0),1),0)}!CVHeatLo}}
\newcommand{\hA}[1]{\heatcell{0.64}{0.19}{#1}#1}
\newcommand{\hI}[1]{\heatcell{0.26}{0.21}{#1}#1}
\newcommand{\hG}[1]{\heatcell{0.42}{0.20}{#1}#1}
\newcommand{\hAb}[1]{\heatcell{0.64}{0.19}{#1}\textbf{#1}}
\newcommand{\hIb}[1]{\heatcell{0.26}{0.21}{#1}\textbf{#1}}
\newcommand{\hGb}[1]{\heatcell{0.42}{0.20}{#1}\textbf{#1}}
\newcommand{\cvmark}{\textcolor{CVBarInk}{\raisebox{0.1ex}{$\scriptstyle\blacklozenge$}}\,}

\newcommand{\cvhead}{\rowcolor{CVTableHead}}
\newcommand{\cvband}{\rowcolor{CVBandTint}}
\newcommand{\cvidrow}{\rowcolor{CVIdentity}}
\newcommand{\cvbandrow}[2]{\cvband\multicolumn{#1}{@{}l@{}}{#2} \\}
\newcommand{\hgain}[1]{\heatcell{3.0}{13.0}{#1}+#1\%}

\arrayrulecolor{CVTableRule}
\newtcblisting[auto counter,number within=section]{promptbox}[2][]{%
  enhanced,
  breakable,
  listing only,
  colback=CVPromptBack,
  colframe=CVPromptRule,
  colbacktitle=CVPromptTitle,
  coltitle=CVTableRule,
  fonttitle=\bfseries\small,
  title={Prompt~\thetcbcounter: #2},
  title after break={Prompt~\thetcbcounter: #2 (continued)},
  boxrule=0.55pt,
  arc=0.8mm,
  left=1.4mm,
  right=1.4mm,
  top=0.9mm,
  bottom=0.9mm,
  before skip=5pt plus 1pt minus 1pt,
  after skip=5pt plus 1pt minus 1pt,
  listing options={
    basicstyle=\ttfamily\scriptsize,
    breaklines=true,
    breakatwhitespace=false,
    columns=fullflexible,
    keepspaces=true,
    showstringspaces=false,
    upquote=true
  },
  #1
}

\hypersetup{
  pdfauthor={Zihan Ma, Taolin Zhang, Jiahao Wang, Shudong Liu, Jiashuai Liu, Yifei Li, Zhuoyi Lin, Minnan Luo},
  pdftitle={Generative Verification of Evolving Code States for Early Feedback and RL Rewards}
}

\graphicspath{{figures/}}
\setlist[itemize]{leftmargin=*,topsep=2pt,itemsep=1pt,parsep=0pt}
\setlist[enumerate]{leftmargin=*,topsep=2pt,itemsep=1pt,parsep=0pt}

\AtBeginDocument{%
  \setlength{\abovedisplayskip}{6pt plus 2pt minus 1pt}%
  \setlength{\belowdisplayskip}{6pt plus 2pt minus 1pt}%
  \setlength{\abovedisplayshortskip}{4pt plus 1pt minus 1pt}%
  \setlength{\belowdisplayshortskip}{4pt plus 1pt minus 1pt}%
}

\newcommand{\methodname}{\textsc{CodeVerifier}}
\newcommand{\rvpg}{\textsc{RVPG}}

\DeclareMathOperator*{\argmax}{arg\,max}

\DeclareMathOperator{\clip}{clip}
\DeclareMathOperator{\Verdict}{verdict}

\theoremstyle{plain}

\newtheorem{proposition}{Proposition}
\newtheorem{corollary}[proposition]{Corollary}

\theoremstyle{definition}

\theoremstyle{remark}

\icmltitlerunning{Generative Verification of Evolving Code States}

\begin{document}

\twocolumn[
  \icmltitle{Generative Verification of Evolving Code States\texorpdfstring{\\}{ }for Early Feedback and RL Rewards}

  \begin{icmlauthorlist}
    \icmlauthor{Zihan Ma}{xjtu}
    \icmlauthor{Taolin Zhang}{ntu}
    \icmlauthor{Jiahao Wang}{xjtu}
    \icmlauthor{Shudong Liu}{um}
    \icmlauthor{Jiashuai Liu}{xjtu}
    \icmlauthor{Yifei Li}{xjtu}
    \icmlauthor{Zhuoyi Lin}{astar}
    \icmlauthor{Minnan Luo}{xjtu}
  \end{icmlauthorlist}

  \icmlaffiliation{xjtu}{Xi'an Jiaotong University, Xi'an, China}
  \icmlaffiliation{ntu}{Nanyang Technological University, Singapore}
  \icmlaffiliation{um}{University of Macau, Macau, China}
  \icmlaffiliation{astar}{A*STAR, Singapore}

  \icmlcorrespondingauthor{Zihan Ma}{mazihan880@stu.xjtu.edu.cn}
  \icmlcorrespondingauthor{Minnan Luo}{minnluo@xjtu.edu.cn}

  \icmlkeywords{Code Verification, Generative Verifier, Reinforcement Learning with Verifiable Rewards, Software Engineering}

  \vskip 0.14in
]

\printAffiliationsAndNotice{}

\begin{abstract}
Code generation in competitive programming and repository-level engineering is a sequence of decisions over code states: complete programs, ongoing edits, and repository patches. Reinforcement learning with verifiable rewards improves these decisions beyond demonstrations when the policy gets reliable feedback before acting. At scale, short test prefixes leave candidates tied, deeper suites incur long latency tails, intermediate edits lack runnable entry points, and querying frontier models at every step is too costly. We turn this missing feedback into a reusable signal with \methodname{}, a generative verifier that judges code states before final testing, outputting a rationale, repair-relevant line regions, and a verdict. Execution outcomes show whether a state succeeds, and successful repairs show where a failed state must change; a two-stage procedure projects this evidence into structured targets and optimizes verdicts and regions with separate field-wise signals. \methodname{} beats size-matched prompting judges by $3.2$ points, exceeds near-scale scalar reward models by over $12$ points, and surpasses its 397B teacher at 9B. On LiveCodeBench residual errors, one 9B judgment matches eight extra tests; on the hardest TACO slice, matched-recall execution is $6.5\times$ slower even with idealized 64-way parallelism. Used as a reward, it improves candidate selection, distinguishes successful edits, and raises final task success, filling the feedback vacuum and replacing repeated executions.

\end{abstract}

\section{Introduction}
\label{sec:introduction}

\begin{figure}[t]
  \centering
  \includegraphics[width=\columnwidth]{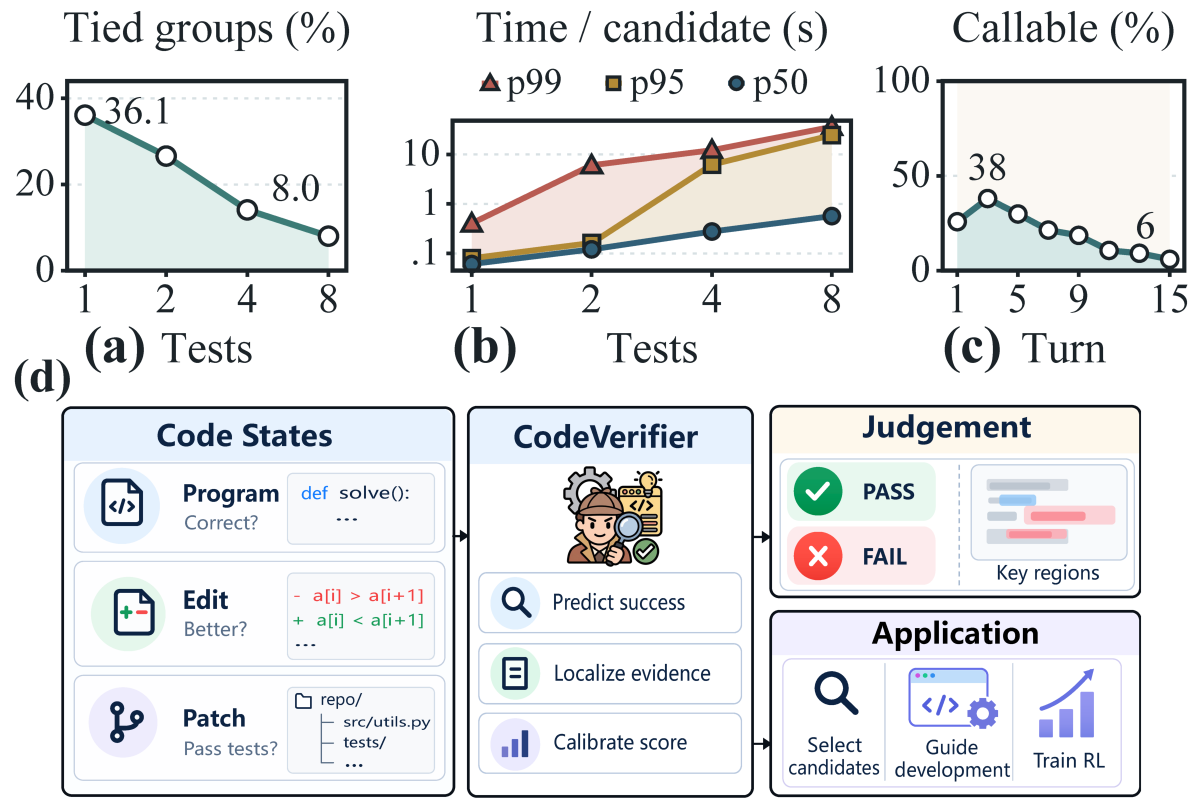}
  \caption{Execution gaps and early verification. (a) Short test prefixes leave LiveCodeBench candidate groups tied; (b) deeper execution has a long latency tail; (c) intermediate CollabLLM turns on BigCodeBench lack the entry point required by final tests; (d) \methodname{} returns structured judgments for candidate selection, editing, and policy learning before final testing.}
  \label{fig:execution-gaps}
\end{figure}

Code models increasingly act as sequential decision makers over code states. Competitive-programming systems sample and rank many candidate programs~\citep{doi:10.1126/science.abq1158,jain2025livecodebench}, and repository agents navigate projects, call tools, and edit several files over many turns~\citep{jimenez2024swebench,NEURIPS2024_5a7c9475,ICLR2025_a4b6ad6b,pmlr-v267-miserendino25a}. Reinforcement learning with verifiable rewards (RLVR) improves such policies beyond demonstration data by turning execution outcomes into rewards, from CodeRL, RLTF, and RLEF to DeepSeek-R1 and Agent-RLVR~\citep{NEURIPS2022_8636419d,DBLP:journals/tmlr/LiuZXF00Y23,pmlr-v267-gehring25a,D14nature,da2025agentrlvrtrainingsoftwareengineering}. All of these loops presuppose a reliable reward at the moment the policy selects its next candidate, edit, or update.

On LiveCodeBench, short test prefixes leave many candidate groups tied, giving the same signal to a correct program and to an incorrect one whose bug has not yet been triggered (Figure~\ref{fig:execution-gaps}a). Deeper suites separate them at the price of a latency tail that grows with the candidate pool (Figure~\ref{fig:execution-gaps}b). Many intermediate states of multi-turn CollabLLM trajectories on BigCodeBench lack the callable entry point that final tests require (Figure~\ref{fig:execution-gaps}c), and repository repairs must clear environment setup and project builds before any test returns. Generated tests and dynamic test allocation broaden coverage, yet their cost still grows with the number of candidates and turns~\citep{chen2023codet,ma-etal-2025-dynamic}. Learned verifiers lower this cost along separate lines: prompting-based judges such as CodeJudge query a general model for each program~\citep{tong-zhang-2024-codejudge}, and outcome reward models such as CodeScaler, AceCodeRM, CodeRM-NT, and SWE-RM return one scalar per program or patch~\citep{zhu2026codescalerscalingcodellm,zeng-etal-2025-acecoder,xia-etal-2026-coderm,shum2026swerm}. Each line covers a single input form and leaves the location of a failure unspecified.

\methodname{} supplies this signal before final tests return. It maps a task and a code state (a complete program, an intermediate edit, or a patch-linked repository view) to a structured judgment consisting of a rationale, repair regions, and a verdict. Two observations shape its training. First, development histories already contain localization labels: execution outcomes record whether a state succeeds, and the subsequent successful repair records where a failed state had to change. Regions are scored by line overlap with that repair, directing inspection while accommodating the several valid fixes a failure may admit. Teacher judgments do not supply this grounding on their own; at 9B, fine-tuning on verdict-correct responses from a Qwen3.5-397B-A17B teacher~\citep{qwen3.5} leaves region IoU below the untrained base ($0.284$ versus $0.304$), whereas Stage~I (evidence projection) snaps teacher regions onto observed repairs and raises it to $0.387$. Second, among judgments with nonzero feedback on both fields, $18.15\%$ receive verdict and region feedback of opposite sign, causing a merged scalar reward to cancel the two signals. Stage~II, Region-aware Verifier Policy Gradient (\rvpg{}), routes each advantage to its own output tokens: using the exact same rewards and updated tokens, a merged scalar advantage ends below its SFT initialization at all three scales, whereas field-wise routing raises the joint score $G$ by $0.064$--$0.082$ over Projected SFT ($0.072$--$0.086$ over the merged control). Because the verifier scores every rollout at every policy update, we train compact 2B, 4B, and 9B models:

\begin{itemize}[topsep=2pt,itemsep=2pt,parsep=0pt,leftmargin=*]
  \item We formulate verification over evolving code states with one structured interface for programs, edits, and repository views, trained by repair-grounded evidence projection and field-wise \rvpg{}. At 9B, $G$ rises from $0.462$ (teacher-target SFT) to $0.553$ (projection) and $0.617$ (\rvpg{}), and full \rvpg{} attains the highest $G$ in all 21 comparisons against seven Stage-II ablations across three scales.
  \item We show that compact structured verifiers outperform scalar code reward models and prompting-based judges. On 1,435 held-out states, \methodname{}-9B reaches $84.87\%$ balanced accuracy, $12.41$ and $12.84$ points above AceCodeRM-7B and CodeScaler-8B, exceeds size-matched CodeJudge by $3.2$ points on average, and surpasses its 397B teacher in binary accuracy ($87.67\%$ versus $85.37\%$); a verdict-only SFT model on the same backbone and splits reaches $76.52\%$.
  \item We show that early judgments accelerate feedback and improve policy learning. One 9B judgment detects $81.25\%$ of LiveCodeBench errors surviving the first eight tests, matching eight additional uniformly sampled tests; for incorrect TACO candidates passing at least $99\%$ of the full suite, matched-recall execution takes $419\times$ longer serially and $6.5\times$ longer under idealized 64-process parallelism. As an RLVR reward for a Qwen3.5-4B policy, \methodname{} outperforms five-test execution and Qwen3.5-9B rewards in all six paired seeds (exact sign test, $p=0.031$) on 236 OpenR1, 175 LiveCodeBench v6, and 500 SWE-bench Verified tasks.
\end{itemize}

\section{Code States, Verdicts, and Repair Evidence}
\label{sec:formulation}

We model code generation and revision as a sequence of visible states $(\boldsymbol S_t)_{t\ge0}$, where $\boldsymbol S_t$ contains the task, current code, and interaction history. An observation map $\mathcal R_g$ formats $\boldsymbol S_t$ into one of four input forms $g\in\mathcal G=\{\mathsf{sol},\mathsf{turn},\mathsf{prefix},\mathsf{repo}\}$, corresponding to a complete program, an editing state, a trajectory prefix, or a patch-linked repository view. Letting $Y_g\in\{0,1\}$ denote the binary success indicator of the visible record, we write
\begin{align}
  \boldsymbol Z_g=\mathcal R_g(\boldsymbol S_t), \quad
  q^g(\boldsymbol z_g)=\mathbb{P}_g(Y_g=1\mid \boldsymbol Z_g=\boldsymbol z_g),
  \label{eq:state-value}
\end{align}
where $\mathbb P_g$ is the data-collection distribution over tasks, records, and outcomes. For complete programs and editing states, $Y_g$ indicates current-code success; for a trajectory prefix, it indicates the final outcome of the recorded continuation. A repository patch $p$ carries project-test outcome $Y_p$ and a set of numbered candidate-file views $\mathcal Z(p)=\{\boldsymbol z_{p,h}\}_{h=1}^{H_p}$. View scores are averaged when a patch-level score is required for ranking or policy learning, and each view's repair target consists of the repair-associated lines visible in that snapshot. Training uses $\mathsf{sol}$ and $\mathsf{repo}$, while evaluation also tests $\mathsf{turn}$ and $\mathsf{prefix}$ (Appendix~\ref{app:repo-view-unit}).

Each input form pairs with a verdict interface $\iota$ defining verdict set $\mathcal V_{g,\iota}$ and success subset $\mathcal V_{g,\iota}^+$. Competitive programs use $\mathcal V_{\mathsf{sol}}=\{\mathrm{AC},\mathrm{WA},\mathrm{TLE},\mathrm{CE}\}$ with $\mathcal V_{\mathsf{sol}}^+=\{\mathrm{AC}\}$ (accepted, wrong answer, time limit exceeded, compilation error); the binary competitive interface ($\iota=\mathsf{bin}$) collapses non-$\mathrm{AC}$ outcomes into failure. Repository views use $\mathcal V_{\mathsf{repo}}=\{\mathrm{PASS},\mathrm{FAIL}\}$ with $\mathcal V_{\mathsf{repo}}^+=\{\mathrm{PASS}\}$, and editing states or trajectory prefixes inherit the interface of their evaluation records. We omit $\iota$ when unambiguous.

For inputs with numbered lines, the structured output is $\boldsymbol y=(\chi,\mathcal B,v)$, where $\chi$ is a concise rationale, $v\in\mathcal V_{g,\iota}$ is the verdict, and $\mathcal B=((b_a,\kappa_a))_{a=1}^{N_{\mathrm{reg}}}$ is an importance-ordered sequence of repair regions. Each region pairs a line interval $b_a=[\ell_a,u_a]$ ($1\leq\ell_a\leq u_a\leq L^{\mathrm{code}}$) with a brief explanation $\kappa_a$. Successful states take an empty region sequence; trajectory prefixes lack stable line coordinates and emit only $(\chi,v)$. Table~\ref{tab:notation-summary} in Appendix~\ref{app:notation-reference} provides a complete reference of symbols and ablation names.

\subsection{Verifier Readouts}

Let $\boldsymbol\phi$ denote a trained checkpoint and $\boldsymbol y\sim\pi_{\boldsymbol\phi}(\cdot\mid\boldsymbol z_g,\iota)$ a sampled response. With verdict utility $\nu_{g,\iota}(v)=\mathbf 1[v\in\mathcal V_{g,\iota}^+]$, repeated judgments aggregate via generative utility:
\begin{align}
  s_{\boldsymbol\phi}^{\mathrm{gen},g,\iota}(\boldsymbol z_g)
  =\mathbb{E}_{\boldsymbol y\sim\pi_{\boldsymbol\phi}(\cdot\mid\boldsymbol z_g,\iota)}
      \!\left[\nu_{g,\iota}(\Verdict(\boldsymbol y))\right].
  \label{eq:generative-readout}
\end{align}
A single judgment yields a discrete verdict, while repeated judgments compare candidates by mean utility.

A complementary continuous readout uses the conditional log-probability $\ell_{\boldsymbol\phi}(v;\boldsymbol z_g,\iota)$ of each verdict label after a fixed verdict-field prefix:
\begin{align}
  s_{\boldsymbol\phi}^{\mathrm{lab},g,\iota}(\boldsymbol z_g)
  =\frac{\sum_{v\in\mathcal V_{g,\iota}^{+}}
      \exp\ell_{\boldsymbol\phi}(v;\boldsymbol z_g,\iota)}
    {\sum_{u\in\mathcal V_{g,\iota}}
      \exp\ell_{\boldsymbol\phi}(u;\boldsymbol z_g,\iota)}.
  \label{eq:label-readout-main}
\end{align}
For a binary interface, Equation~\eqref{eq:label-readout-main} is the sigmoid of the success--failure label margin. Continuous comparisons use this margin, repeated candidate selection uses Equation~\eqref{eq:generative-readout}, and repository policy rewards average normalized $\mathrm{PASS}$ scores across a patch's views (Appendix~\ref{app:prompt-templates}).

\subsection{Repair-Grounded Supervision}

Each training instance is a tuple $d_i=(g_i,\boldsymbol z_i,v_i^\star,\Gamma_i^\star)$ with $g_i\in\{\mathsf{sol},\mathsf{repo}\}$, where execution supplies the verdict $v_i^\star$ and subsequent successful repairs supply visible repair-associated intervals $\Gamma_i^\star=\{\gamma_{i,h}^\star\}_{h=1}^{K_i}$. Successful instances have $\Gamma_i^\star=\varnothing$ ($K_i=0$); failed instances used for region supervision have $K_i\geq 1$.

A teacher model $\pi_{\mathrm{teach}}$, instantiated as Qwen3.5-397B-A17B~\citep{qwen3.5}, generates candidate responses $\mathcal Y_i=\{\boldsymbol y_{i,j}\}_{j=1}^{J_i}$. Execution determines the verdict target, while successful repairs determine which lines enter region supervision. With $\Lambda(\cdot)$ denoting the union of lines covered by a region set, line-level overlap $\operatorname{IoU}_{\mathrm{line}}(\mathcal B,\Gamma)=|\Lambda(\mathcal B)\cap\Lambda(\Gamma)|/|\Lambda(\mathcal B)\cup\Lambda(\Gamma)|$ filters candidates and scores evaluation, and one-dimensional generalized IoU (GIoU) replaces it during online training to account for distance between disjoint intervals.

For a failed instance, let $\mathcal J_i^{\mathrm{ok}}$ index teacher responses with the correct verdict and define the best teacher-region overlap
\begin{align}
  \eta_i^{\mathrm{teach}}
  =\max_{j\in\mathcal J_i^{\mathrm{ok}}}
    \operatorname{IoU}_{\mathrm{line}}(\mathcal B_{i,j},\Gamma_i^\star).
  \label{eq:teacher-quality-main}
\end{align}
Let $c_i^{\mathrm{cov}}$ indicate that every repair interval overlaps a region from a verdict-correct teacher response. Failed instances split into two training stages:
\begin{align}
  \mathcal I_{\mathrm{SFT}}^-
  &=\{i\mid K_i\geq1,\ \eta_i^{\mathrm{teach}}>0.80,\ c_i^{\mathrm{cov}}=1\}, \nonumber\\
  \mathcal I_{\mathrm{online}}^-
  &=\{i\mid K_i\geq1,\ 0.60\leq\eta_i^{\mathrm{teach}}\leq0.80\}.
  \label{eq:stage-quality-main}
\end{align}
High-overlap cases form supervised targets, while intermediate-overlap cases retain execution and repair evidence for online optimization. Successful instances are partitioned by source and form; those entering SFT have a verdict-correct teacher response with empty regions.

For each failed SFT instance, evidence projection fixes the verdict to $v_i^\star$, projects region coordinates onto retained repair intervals $\mathcal B_i^\star$, and selects a verdict-correct rationale $\chi_i^\star$ (successful instances take $v_i^\star$, empty regions, and the teacher rationale):
\begin{align}
  \boldsymbol y_i^\star
  :=\Pi_{\mathrm{ev}}(\mathcal Y_i;v_i^\star,\Gamma_i^\star)
  =(\chi_i^\star,\mathcal B_i^\star,v_i^\star).
  \label{eq:structured-target}
\end{align}
Both stages combine competitive programs from AtCoder and NowCoder with repository views from SWE-Gym and R2E-Gym~\citep{pmlr-v267-pan25g,jain2025regym}. All splits are disjoint at the problem or repository-task level and ordered chronologically by release or issue creation time, with earlier tasks for training, intermediate tasks for validation, and the latest tasks for testing. Teacher candidates are generated strictly after fixing the split (Appendices~\ref{app:target-construction} and~\ref{app:data-prompt-protocol}; Figure~\ref{fig:data-supervision}).

\section{Repair-Grounded, Field-Wise Training}
\label{sec:method}

\begin{figure*}[t]
  \centering
  \includegraphics[width=0.96\textwidth]{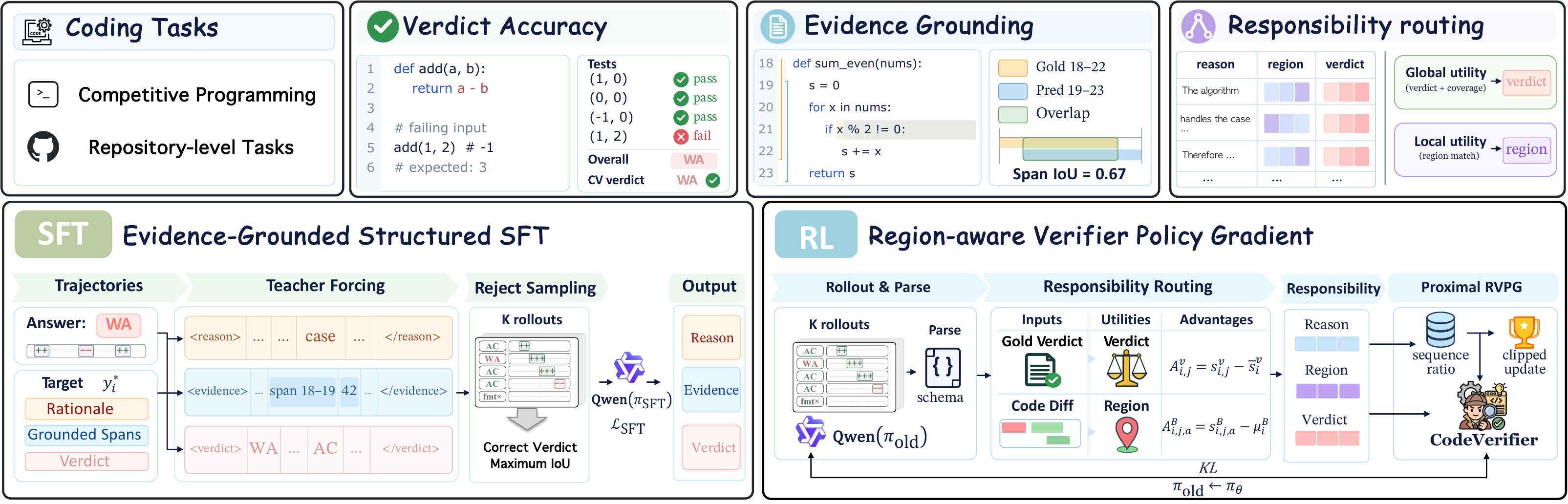}
  \caption{Two-stage training of \methodname{}. Stage~I snaps verdict-correct teacher judgments onto execution outcomes and observed repair regions to form structured SFT targets. Stage~II (\rvpg{}) routes the global verdict advantage and each local 1D-GIoU region advantage to disjoint token fields, with a KL surrogate on the rationale.}
  \label{fig:two-stage-training}
\end{figure*}

\methodname{} is trained in two stages (Figure~\ref{fig:two-stage-training}), each targeting a specific failure mode of naive training. Teacher regions only approximate the lines a repair changes, so Stage~I snaps them onto observed repair intervals before likelihood training. A single sequence-level reward cannot distinguish a correct verdict with a misplaced region from the reverse, so Stage~II (\rvpg{}) assigns each output field its own advantage. Both stages optimize parameters $\boldsymbol\theta$, and the final checkpoint $\boldsymbol\phi$ provides verdicts, sampled utilities, and label scores.

\subsection{Stage I: Evidence Projection}

Stage~I jointly learns the rationale, repair regions, and verdict in Equation~\eqref{eq:structured-target}. With target length $L_i=|\boldsymbol y_i^\star|$, the autoregressive objective is
\begin{align}
  \mathcal L_{\mathrm{SFT}}(\boldsymbol\theta)
  ={}&-\frac{1}{\sum_{i\in\mathcal I_{\mathrm{SFT}}} L_i} \nonumber\\
  &\times\sum_{i\in\mathcal I_{\mathrm{SFT}}} \sum_{t=1}^{L_i}
  \log\pi_{\boldsymbol\theta}(y_{i,t}^\star\mid\boldsymbol z_i,\boldsymbol y_{i,<t}^\star).
  \label{eq:sft-objective}
\end{align}
Teacher-target SFT and evidence-projected SFT share the same instances, initialization, output schema, and likelihood objective; the projected variant aligns region coordinates with retained repair evidence while keeping execution-verified verdicts. This isolates the gain from evidence projection in Table~\ref{tab:three-size}. The trained weights $\boldsymbol\theta_{\mathrm{SFT}}$ initialize online optimization, and a frozen copy defines the reference policy $\pi_{\mathrm{ref}}$.

\subsection{Stage II: Field-Wise Policy Gradient (\rvpg{})}

During Stage~II, for each input $\boldsymbol z_i$ the old policy samples $M_i\geq2$ responses $\boldsymbol y_{i,j}=(\chi_{i,j},\mathcal B_{i,j},\widehat v_{i,j})\sim\pi_{\mathrm{old}}(\cdot\mid\boldsymbol z_i)$. Execution evaluates the verdict through a nonnegative misclassification-cost matrix $\mathbf C^{(g)}$ with zero diagonal:
\begin{align}
  r^{\mathrm v}_{i,j}
  =
  \begin{cases}
    \zeta_v, & \widehat v_{i,j}=v_i^\star,\\
    -\zeta_v[\mathbf C^{(g_i)}]_{v_i^\star,\widehat v_{i,j}},
      & \widehat v_{i,j}\ne v_i^\star,
  \end{cases}
  \qquad \zeta_v>0.
  \label{eq:verdict-utility-main}
\end{align}
Predicted regions are matched one-to-one with repair-associated intervals by one-dimensional GIoU~\citep{8953982}. Match quality defines each region block's local utility $s^{\mathrm B}_{i,j,a}$, with a penalty for unmatched predictions. Global utility $s^{\mathrm v}_{i,j}$ combines verdict reward with region completeness: failed states penalize missed repair regions and incomplete line coverage, whereas successful states reward empty region outputs.

A judgment with the correct verdict and a misplaced region earns a positive verdict advantage and a negative region advantage; summing them into one scalar can reinforce the wrong lines or erase the verdict signal (Proposition~\ref{prop:scalar-cancellation}). \rvpg{} prevents this cancellation by routing each advantage to its own output tokens. Let $\mathcal T^{\mathrm v}_{i,j}$ and $\mathcal T^{\mathrm B}_{i,j,a}$ be the pairwise disjoint token index sets for the verdict and for region block $a\in\{1,\ldots,|\mathcal B_{i,j}|\}$. With global group mean $\bar s_i^{\mathrm v}=\frac{1}{M_i}\sum_{j=1}^{M_i}s^{\mathrm v}_{i,j}$ and local reference $\mu_i^{\mathrm B}$ (group mean optionally blended with a fixed quality anchor; Appendix~\ref{app:region-routing-details}), the field-wise token advantage is
\begin{align}
  A^{\mathrm{tok}}_{i,j,t}
  =
  \begin{cases}
    \alpha_B(s^{\mathrm B}_{i,j,a}-\mu_i^{\mathrm B}),
      & t\in\mathcal T^{\mathrm B}_{i,j,a},\\
    \alpha_v(s^{\mathrm v}_{i,j}-\bar s_i^{\mathrm v}),
      & t\in\mathcal T^{\mathrm v}_{i,j},\\
    0, & \text{otherwise},
  \end{cases}
  \label{eq:token-routing}
\end{align}
with positive scales $\alpha_v,\alpha_B$. Verdict tokens receive the global advantage, each region block receives its own matching advantage, and rationale tokens are regularized by a Kullback--Leibler (KL) surrogate.

Let $w_{i,j,t}\in\{0,1\}$ mark non-padding tokens, $n_{i,j}=\sum_t w_{i,j,t}>0$, and $h_{i,j,t},h^{\mathrm{old}}_{i,j,t},h^{\mathrm{ref}}_{i,j,t}$ denote token log-probabilities under $\pi_{\boldsymbol\theta}$, $\pi_{\mathrm{old}}$, and $\pi_{\mathrm{ref}}$. The length-normalized sequence ratio and its position-wise stop-gradient surrogate are
\begin{align}
  \rho_{i,j}
  &=\exp\!\left[\frac{1}{n_{i,j}}\sum_t w_{i,j,t}
    \bigl(h_{i,j,t}-h^{\mathrm{old}}_{i,j,t}\bigr)\right], \nonumber\\
  \widetilde\rho_{i,j,t}
  &=\mathrm{sg}[\rho_{i,j}]
    \exp\!\bigl(h_{i,j,t}-\mathrm{sg}[h_{i,j,t}]\bigr).
  \label{eq:main-ratios}
\end{align}
The geometric mean $\rho_{i,j}$ sets a shared clipping scale following GSPO~\citep{zheng2025groupsequencepolicyoptimization}, while stop-gradient $\mathrm{sg}[\cdot]$ removes cross-token derivatives so each token receives only its assigned field advantage. Defining $d_{i,j,t}=h^{\mathrm{ref}}_{i,j,t}-h_{i,j,t}$, $k_{i,j,t}=e^{d_{i,j,t}}-d_{i,j,t}-1$, and $\bar\rho_{i,j,t}=\clip(\widetilde\rho_{i,j,t},1-\epsilon_-,1+\epsilon_+)$, \rvpg{} minimizes over batch $\mathfrak B$:
\begin{align}
  \mathcal L_{\mathrm{RVPG}}(\boldsymbol\theta)
  ={}&\frac{1}{|\mathfrak B|}\sum_{(i,j)\in\mathfrak B}\frac{1}{n_{i,j}}
  \sum_t w_{i,j,t}\Bigl[\beta k_{i,j,t} \nonumber\\
  &-\min\!\bigl\{
    \widetilde\rho_{i,j,t}A^{\mathrm{tok}}_{i,j,t},\,
    \bar\rho_{i,j,t}A^{\mathrm{tok}}_{i,j,t}\bigr\}\Bigr],
  \label{eq:rvpg-objective}
\end{align}
with PPO/GRPO-style clipping widths $0<\epsilon_-<1$, $\epsilon_+>0$, and KL weight $\beta\geq0$~\citep{schulman2017proximalpolicyoptimizationalgorithms,shao2024deepseekmathpushinglimitsmathematical}. When the task advantage dominates the local KL contribution and the response-level ratio is unclipped, Corollary~\ref{cor:fieldwise-alignment} (Appendix~\ref{app:routing-proof}) gives strict alignment between each verdict or region position and its assigned advantage:
\begin{align*}
  \operatorname{sign}\!\left(-\frac{\partial\mathcal L_{\mathrm{RVPG}}}
  {\partial h_{i,j,t}}\right)
  =\operatorname{sign}\!\left(A^{\mathrm{tok}}_{i,j,t}\right).
\end{align*}
All positions update shared parameters $\boldsymbol\theta$, yielding the final checkpoint $\boldsymbol\phi$ for verification, candidate selection, and downstream RLVR rewards.

\begin{table*}[t]
  \caption{Main results and ablations. Verdict rows report structured-output binary (Bin.) and four-way (Exact) accuracy on competitive programs and repository-view accuracy (Repo); dedicated binary-protocol results appear in Figure~\ref{fig:binary-domain-breakdown}. Joint rows pool exact accuracy $A$ and failed-instance repair-region IoU $I$, with $G=\sqrt{AI}$ computed before rounding. Darker cells indicate higher values, and \cvmark{} marks the full model.}
  \label{tab:three-size}
  \label{tab:shared-routing-control}
  \centering
  \footnotesize
  \renewcommand{\arraystretch}{0.92}
  \begin{tabular*}{\textwidth}{@{\extracolsep{\fill}}lccccccccc@{}}
    \toprule
    & \multicolumn{3}{c}{\textbf{2B}}
      & \multicolumn{3}{c}{\textbf{4B}}
      & \multicolumn{3}{c}{\textbf{9B}} \\
    \cmidrule(lr){2-4}\cmidrule(lr){5-7}\cmidrule(lr){8-10}
    \cvhead
    \textsc{Verdict}
      & Bin. & Exact & Repo
      & Bin. & Exact & Repo
      & Bin. & Exact & Repo \\
    \midrule
    \cvidrow
    \cvmark\textbf{\methodname{}}
      & 0.804 & 0.696 & 0.846
      & 0.839 & 0.757 & 0.850
      & \textbf{0.887} & \textbf{0.807} & \textbf{0.861} \\
    \midrule
    \cvhead
    \textsc{Joint}
      & $A$ & $I$ & $G$
      & $A$ & $I$ & $G$
      & $A$ & $I$ & $G$ \\
    \midrule
    \cvidrow
    \cvmark\textbf{\methodname{}}
      & \hA{0.747} & \hI{0.374} & \hG{0.528}
      & \hA{0.789} & \hI{0.446} & \hG{0.593}
      & \hAb{0.825} & \hIb{0.461} & \hGb{0.617} \\
    \midrule
    \cvband
    \multicolumn{10}{@{}l@{}}{\textsc{Ablations}\quad\textit{Stage\;I\,---\,Evidence projection}} \\
    Base
      & \hA{0.526} & \hI{0.144} & \hG{0.276}
      & \hA{0.659} & \hI{0.274} & \hG{0.425}
      & \hA{0.724} & \hI{0.304} & \hG{0.469} \\
    Teacher SFT
      & \hA{0.675} & \hI{0.222} & \hG{0.387}
      & \hA{0.758} & \hI{0.283} & \hG{0.463}
      & \hA{0.753} & \hI{0.284} & \hG{0.462} \\
    Projected SFT
      & \hA{0.718} & \hI{0.293} & \hG{0.458}
      & \hA{0.736} & \hI{0.355} & \hG{0.511}
      & \hA{0.792} & \hI{0.387} & \hG{0.553} \\
    \cmidrule(lr){1-10}
    \cvband
    \multicolumn{10}{@{}l@{}}{\textit{Stage\;II\,---\,Field-wise online optimization}} \\
    w/o R-adv.
      & \hA{0.725} & \hI{0.285} & \hG{0.455}
      & \hA{0.739} & \hI{0.349} & \hG{0.508}
      & \hA{0.797} & \hI{0.386} & \hG{0.555} \\
    Shared adv.
      & \hA{0.730} & \hI{0.305} & \hG{0.472}
      & \hA{0.758} & \hI{0.375} & \hG{0.533}
      & \hA{0.794} & \hI{0.392} & \hG{0.558} \\
    Shared, routed
      & \hA{0.725} & \hI{0.283} & \hG{0.453}
      & \hA{0.737} & \hI{0.349} & \hG{0.507}
      & \hA{0.781} & \hI{0.380} & \hG{0.545} \\
    w/o repo
      & \hA{0.676} & \hI{0.298} & \hG{0.449}
      & \hA{0.793} & \hI{0.373} & \hG{0.544}
      & \hA{0.803} & \hI{0.384} & \hG{0.555} \\
    w/o sol.
      & \hA{0.732} & \hI{0.307} & \hG{0.474}
      & \hA{0.800} & \hI{0.393} & \hG{0.561}
      & \hA{0.804} & \hI{0.389} & \hG{0.559} \\
    w/o empty fb.
      & \hA{0.732} & \hI{0.310} & \hG{0.476}
      & \hA{0.794} & \hI{0.378} & \hG{0.548}
      & \hA{0.795} & \hI{0.384} & \hG{0.553} \\
    w/o line cov.
      & \hA{0.698} & \hI{0.311} & \hG{0.466}
      & \hA{0.806} & \hI{0.376} & \hG{0.551}
      & \hA{0.800} & \hI{0.384} & \hG{0.554} \\
    \bottomrule
  \end{tabular*}
\end{table*}

\begin{figure*}[b]
  \centering
  \begin{minipage}[c]{.44\textwidth}
    \centering
    \captionsetup{type=table}
    \caption{Balanced accuracy (BAcc) against released scalar reward-model checkpoints on the 1,435-state test set.}
    \label{tab:direct-rm-main}
    \footnotesize
    \setlength{\tabcolsep}{6pt}
    \renewcommand{\arraystretch}{0.96}
    \begin{tabular*}{\linewidth}{@{\extracolsep{\fill}}lcr@{}}
      \toprule
      \cvhead
      Model & Scale & Test BAcc (\%) \\
      \midrule
      CodeScaler & 1.7B & 65.77 \\
      CodeScaler & 8B & 72.03 \\
      AceCodeRM & 7B & 72.46 \\
      \cvidrow
      \cvmark\textbf{\methodname{}} & 9B & \textbf{84.87} \\
      \bottomrule
    \end{tabular*}
  \end{minipage}\hfill
  \begin{minipage}[c]{.53\textwidth}
    \centering
    \includegraphics[width=\linewidth]{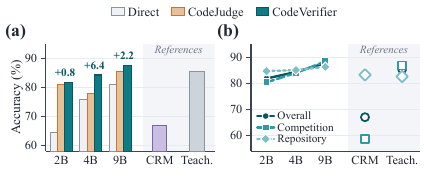}
    \caption{Binary verdict accuracy by matched size (a) and domain (b). Labels show \methodname{}--CodeJudge gains (pp); CodeRM-NT (CRM) and Teacher form a separate reference block.}
    \label{fig:binary-domain-breakdown}
  \end{minipage}
\end{figure*}

\section{Verification Capability and Code Decisions}
\label{sec:experiments}
\label{sec:results}

\subsection{Evaluation Protocol}

Our main test spans two code domains with the verdict interfaces defined in Section~\ref{sec:formulation}: chronologically held-out competitive programs from AtCoder and NowCoder and patch-linked repository views from SWE-Gym and R2E-Gym, totaling 1,435 held-out code states. We train \methodname{} on Qwen3.5 backbones at 2B, 4B, and 9B and compare on this identical input pool against size-matched base models, released CodeScaler~\citep{zhu2026codescalerscalingcodellm} and AceCodeRM~\citep{zeng-etal-2025-acecoder} checkpoints, and the published two-pass semantic judge CodeJudge~\citep{tong-zhang-2024-codejudge} under a dedicated binary protocol. All checkpoints are selected on validation and fixed prior to testing.

The structured main test uses one deterministic judgment per record and reports exact task-label accuracy $A_{\mathrm{exact}}$ (abbreviated $A$), binary success accuracy $A_{\mathrm{bin}}$, failed-instance repair-region line IoU $I_{\mathrm{err}}$ (abbreviated $I$), and their pooled geometric mean $G=\sqrt{AI}$. Auxiliary evaluations then use paired edits, per-test outcomes, editing states, final project outcomes, and within-task candidate sets according to the question being tested (Appendix~\ref{app:data-prompt-protocol}).

\subsection{Main Results}

\begin{figure*}[t]
  \centering
  \includegraphics[width=0.96\textwidth]{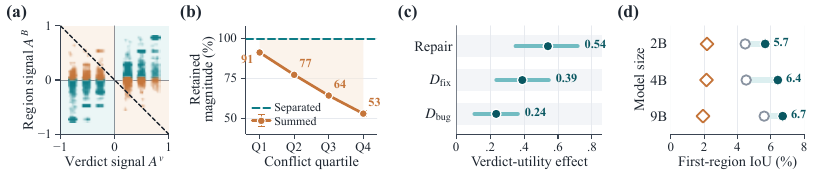}
  \caption{Field feedback and repair correspondence. (a) Centered verdict/region signals; shading marks sign agreement and the anti-diagonal exact cancellation ($A^v+A^B=0$). (b) Summed-signal retention; dashed line: separated-field reference; error bars: one candidate-group bootstrap SD. (c) 9B verified-repair, $D_{\mathrm{fix}}$, and $D_{\mathrm{bug}}$ effects (95\% bootstrap intervals). (d) UOJ-Bench first-region IoU; open diamonds, open circles, and filled circles mark same-file translations, Base, and \methodname{}.}
  \label{fig:mechanism-semantic}
\end{figure*}

\begin{figure*}[b]
  \centering
  \includegraphics[width=0.96\textwidth]{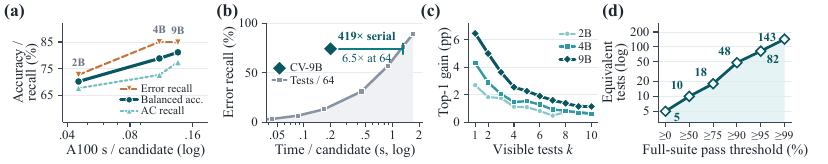}
  \caption{Verification quality and execution cost. (a) LiveCodeBench accuracy and recall versus amortized A100 time. (b) TACO error recall after $\geq 99\%$ full-suite pass: one 9B judgment versus idealized 64-process execution. (c) Top-1 gain from five-judgment tie-breaking over $k=1,\ldots,10$ visible tests. (d) Uniform full-suite tests matching 9B recall across pass thresholds.}
  \label{fig:test-verifier-frontier}
\end{figure*}

\begin{itemize}[leftmargin=*,topsep=2pt,itemsep=2pt,parsep=0pt]
  \item \textbf{Repair grounding and field-wise routing drive every scale} (Table~\ref{tab:three-size}). At 9B, teacher-target SFT leaves $G$ at the Base level ($0.462$ versus $0.469$), whereas evidence projection on identical instances lifts $G$ to $0.553$ and raises region IoU $I$ across all scales. Online optimization improves over SFT only when advantages are routed: Shared, routed updates the same verdict and region tokens with one merged advantage and finishes below Projected SFT at all three scales ($0.453$, $0.507$, $0.545$), while full \rvpg{} reaches $G=0.528$, $0.593$, and $0.617$, winning all 21 comparisons against seven Stage-II ablations.
  \item \textbf{Compact structured verifiers outperform scalar reward models and larger judges} (Table~\ref{tab:direct-rm-main}, Figure~\ref{fig:binary-domain-breakdown}). On the 1,435-state test set, \methodname{}-9B achieves $84.87\%$ balanced accuracy, exceeding AceCodeRM-7B ($72.46\%$) by $12.41$ pp, CodeScaler-8B ($72.03\%$) by $12.84$ pp, and CodeScaler-1.7B ($65.77\%$) by $19.10$ pp. Under the dedicated binary protocol, \methodname{} beats size-matched CodeJudge by $3.2$ pp on average; its 9B accuracy ($87.67\%$) surpasses the 397B teacher ($85.37\%$) in both domains, while 4B ($84.32\%$) approaches 9B CodeJudge ($85.44\%$).
  \item \textbf{Matched controls and downstream decisions confirm the gain.} On the same 9B backbone and splits, verdict-only SFT reaches $76.52\%$ binary accuracy (1,098/1,435) versus $87.67\%$ for \methodname{}; across three 100-update seeds, full \rvpg{} beats Shared, routed in every seed (mean $G$: $0.603$ versus $0.530$; Appendix~\ref{app:matched-control}). Five judgments raise Top-1 by up to $+6.46$ pp, and \methodname{} rewards exceed Tests/Qwen by $+1.69$, $+1.52$, and $+1.33$ pp on OpenR1, LiveCodeBench v6, and SWE-bench Verified.
\end{itemize}

\subsection{Verification to Code Decisions}

The main test evaluates a fixed code state. During development, the state changes, execution may reveal only a partial signal, and an agent must turn a judgment into a choice or a policy update. We therefore examine four questions: response to code changes, judgment under limited execution, success prediction during editing, and the use of structured judgments for candidate selection and policy learning.

\paragraph{\textbf{RQ1: Do verdicts and regions respond to repair-associated code changes?}}
We test two forms of evidence response: bidirectional edits that keep task, language, and surrounding code fixed while flipping correctness, and real human repairs from UOJ-Bench~\citep{DBLP:journals/corr/abs-2606-12864} that reveal the lines programmers actually modified.

On a fixed 9B checkpoint, $18.15\pm 0.76\%$ of judgments with nonzero feedback on both fields carry opposite signs (Figure~\ref{fig:mechanism-semantic}a,b); merging them into a shared scalar reverses or zeroes $34.7\%$ of region advantages, lowers region-token gradient cosine to $0.431$, and reduces the gradient-norm ratio to $0.684$, consistent with Proposition~\ref{prop:scalar-cancellation}. Compared with correctness-preserving edits, successful repairs produce a larger rise in verdict utility ($D_{\mathrm{fix}}$) while defect-inducing edits produce a larger fall ($D_{\mathrm{bug}}$; Figure~\ref{fig:mechanism-semantic}c). On UOJ-Bench, the first predicted region overlaps the programmer's subsequent edit more closely than length-preserving same-file translations (by $0.0478$ IoU at 9B) and improves monotonically with scale (Figure~\ref{fig:mechanism-semantic}d; Appendix~\ref{app:rq1-evidence} adds defect-injection and repeated-judgment analyses).

\begin{table*}[t]
  \centering
  \begin{minipage}[t]{.47\textwidth}
    \centering
    \caption{BigCodeBench balanced accuracy (BAcc) and CollabLLM editing-state AUC gain over size-matched Base.}
    \label{tab:state-by-scale}
    \footnotesize
    \setlength{\tabcolsep}{4pt}
    \renewcommand{\arraystretch}{0.96}
    \begin{tabular*}{\linewidth}{@{\extracolsep{\fill}}lrrr@{}}
      \toprule
      & \multicolumn{2}{c}{\textbf{BAcc (\%)}}
        & \multicolumn{1}{c}{\textbf{Edit AUC gain}} \\
      \cmidrule(lr){2-3}\cmidrule(l){4-4}
      \cvhead
      Size & Complete & Edit & Rel.\ $\uparrow$ \\
      \midrule
      2B & 58.8 & 70.0 & +2.3\% \\
      4B & 65.0 & 71.0 & +4.5\% \\
      \cvidrow
      \cvmark 9B & \textbf{72.1} & \textbf{73.2} & \textbf{+6.8\%} \\
      \bottomrule
    \end{tabular*}
  \end{minipage}\hfill
  \begin{minipage}[t]{.50\textwidth}
    \centering
    \caption{Complete-code BAcc by candidate generator and CoderForge repository edit response ($\Delta D$: gain over Base).}
    \label{tab:state-transfer}
    \footnotesize
    \setlength{\tabcolsep}{3.5pt}
    \renewcommand{\arraystretch}{0.96}
    \begin{tabular*}{\linewidth}{@{\extracolsep{\fill}}lrrrrr@{}}
      \toprule
      & \multicolumn{3}{c}{\textbf{Source BAcc (\%)}}
        & \multicolumn{2}{c}{\textbf{Repo edit}} \\
      \cmidrule(lr){2-4}\cmidrule(l){5-6}
      \cvhead
      Size & Teacher & Qwen & MiniMax & $D_{\mathrm{repo}}$ & $\Delta D\!\uparrow$ \\
      \midrule
      2B & 56.5 & 60.6 & 66.0 & .046 & +.087 \\
      4B & 65.6 & 62.4 & 67.4 & .388 & +.134 \\
      \cvidrow
      \cvmark 9B & \textbf{71.6} & \textbf{69.4} & \textbf{77.8} & \textbf{.410} & +.089 \\
      \bottomrule
    \end{tabular*}
  \end{minipage}
\end{table*}

\begin{figure*}[b]
  \centering
  \includegraphics[width=0.96\textwidth]{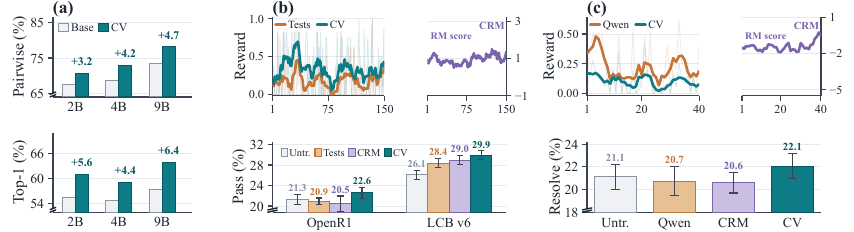}
  \caption{Code decisions. (a) HumanEvalPack pairwise accuracy and BigCodeBench Top-1 selection. (b,c) Reward traces and final pass rates on competitive programming and repository repair for Tests/Qwen, CodeRM-NT (CRM, right axis), and \methodname{} (CV); Untr.\ marks untrained Qwen3.5-4B. Dark lines show moving means; bars report mean $\pm$ sample SD across three paired seeds.}
  \label{fig:decision-utility}
\end{figure*}

\paragraph{\textbf{RQ2: Can model judgments reduce execution cost?}}
After partial execution, candidates passing the visible prefix remain tied until deeper tests run. LiveCodeBench retains per-test outcomes on candidate pools from the same problem for discrimination and serving-time analysis~\citep{jain2025livecodebench}, while out-of-platform TACO suites expose late-surfacing errors~\citep{li2023tacotopicsalgorithmiccode}; Figure~\ref{fig:test-verifier-frontier}d calibrates the uniform-without-replacement test count matching the verifier's recall.

On LiveCodeBench, a single 9B judgment detects $81.25\%$ of incorrect candidates surviving the first eight tests, matching the mean detection rate of eight additional uniformly sampled tests from each candidate's remaining suite. Increasing scale improves accuracy across serving budgets (Figure~\ref{fig:test-verifier-frontier}a), and five-judgment tie-breaking raises Top-1 selection across every test budget $k=1,\ldots,10$ by up to $+6.46$ pp, with the largest gain when execution provides the least information (Figure~\ref{fig:test-verifier-frontier}c). On TACO, errors surfacing later demand deeper suites: for incorrect candidates passing $\geq 99\%$ of the full suite, matched-recall execution takes $419\times$ longer serially than one 9B judgment and remains $6.5\times$ longer even under an idealized 64-process parallel estimate (Figure~\ref{fig:test-verifier-frontier}b,d; Appendix~\ref{app:rq2-efficiency}).

\paragraph{\textbf{RQ3: Does success prediction remain useful during editing?}}
Training uses only complete programs and repository views, so we test transfer to unseen editing states and benchmarks using BigCodeBench complete functions, CollabLLM multi-turn editing states, and CoderForge pre-/post-edit repository views. Across all scales, BAcc rises monotonically on both complete code and editing states, and editing-state ROC AUC improves over the size-matched base at every scale, reaching a $+6.8\%$ relative gain at 9B (Table~\ref{tab:state-by-scale}). Complete-code BAcc also rises across teacher-, Qwen-, and MiniMax-generated candidates, and positive CoderForge $D_{\mathrm{repo}}$ at every scale confirms that eventually passing patches receive larger before-to-after label-margin increases than failing patches (Table~\ref{tab:state-transfer}; Appendix~\ref{app:rq3-development}).

\paragraph{\textbf{RQ4: Can structured judgments improve code decisions?}}
Code decisions span both candidate selection and policy learning. On HumanEvalPack pairwise preference (five judgments per program) and BigCodeBench within-task ranking (one discrete verdict with uniform tie-breaking)~\citep{lambert-etal-2025-rewardbench,zhuo2025bigcodebench}, \methodname{} outperforms size-matched base models across all three scales (Figure~\ref{fig:decision-utility}a).

For RLVR policy learning, all arms start from the same Qwen3.5-4B policy over the same tasks, update window, and paired random seeds. Competitive programming trains three seeds evaluated on 236 OpenR1 and 175 LiveCodeBench v6 problems, comparing five-test mean pass rate, released CodeRM-NT, and one binary \methodname{}-4B judgment; repository repair trains three seeds on BugsInPy evaluated on 500 SWE-bench Verified instances~\citep{jimenez2024swebench}, comparing released CodeRM-NT, Qwen3.5-9B normalized PASS scores, and 9B \methodname{} normalized PASS scores averaged over patch views. \methodname{} achieves the highest mean pass rate on all three benchmarks (Figure~\ref{fig:decision-utility}b,c), outperforming Tests/Qwen by $+1.69$, $+1.52$, and $+1.33$ pp, respectively. Across all six independently trained seed pairs, \methodname{} solves more tasks than its paired Tests/Qwen counterpart in every run ($+3$--$5$ on OpenR1, $+2$--$3$ on LiveCodeBench v6, and $+3$--$12$ on SWE-bench Verified per seed; exact two-sided sign test, $p=0.031$). In an independent 107-task repository-repair sampling diagnostic, \methodname{} assigns distinct scores to most same-task patch groups and raises expected solved tasks at five samples from $5.49$ (untrained) to $8.52\pm 1.49$ across four runs (Appendix~\ref{app:reward-to-policy}).

\section{Related Work}
\label{sec:related}

\paragraph{Execution-based feedback.}
Execution outcomes supervise code policies and rank candidates. CodeRL, RLTF, and RLEF train policies on test feedback, CodeT reranks candidates with generated tests, and dynamic test scaling allocates tests per candidate~\citep{NEURIPS2022_8636419d,DBLP:journals/tmlr/LiuZXF00Y23,pmlr-v267-gehring25a,chen2023codet,ma-etal-2025-dynamic}. Repository benchmarks and training environments extend the same signal to project-level retrieval and repair~\citep{zhang-etal-2023-repocoder,jimenez2024swebench,pmlr-v267-pan25g,jain2025regym}. These methods deliver feedback after execution completes, so their cost grows with the candidate pool and the interaction length. \methodname{} learns from the same outcomes and returns its judgment before execution.

\paragraph{Prompting-based judges and fault-aware rankers.}
CodeJudge prompts a general model to judge program semantics in two passes~\citep{tong-zhang-2024-codejudge}, and generative verifiers cast verification as next-token prediction~\citep{DBLP:conf/iclr/ZhangHBKKA25}. Fault-Aware CodeRanker predicts the failure risk of a program, and LEVER learns candidate correctness from execution outcomes; both rerank complete programs~\citep{NEURIPS2022_5762c579,pmlr-v202-ni23b}. Spectrum-based fault localization, as used by AutoCodeRover, locates faults only once a runnable test suite exists~\citep{10.1145/3650212.3680384}. \methodname{} keeps the generative interface, predicts repair regions without execution from targets grounded in subsequent successful repairs, and extends judgment to intermediate edits and repository views.

\paragraph{Scalar outcome and process reward models.}
Learned reward models score code for policy training and selection. AceCodeRM is trained with synthesized test cases, CodeScaler scales reward models for training and test-time selection, CodeRM-NT rewards code without unit tests, and SWE-RM provides execution-free feedback for software-engineering agents~\citep{zeng-etal-2025-acecoder,zhu2026codescalerscalingcodellm,xia-etal-2026-coderm,shum2026swerm}. Process rewards distribute execution feedback over generation steps or agent trajectories~\citep{li-etal-2025-codeprm,ye-etal-2025-process,gandhi2025agentsastraycoursecorrectingswe}. Each of these models compresses verification into one scalar per program, patch, or step. \methodname{} combines repair-grounded localization targets from evidence projection with field-wise advantage routing under one interface for programs, edits, and repository views. \rvpg{} assigns verdict and region advantages to their own output fields within a GSPO-style length-normalized objective~\citep{zheng2025groupsequencepolicyoptimization,shao2024deepseekmathpushinglimitsmathematical}. Section~\ref{sec:experiments} compares \methodname{} directly with CodeScaler, AceCodeRM, and CodeRM-NT, and Appendix~\ref{app:related-work} extends this discussion.

\section{Conclusion}
\label{sec:conclusion}

\methodname{} turns two byproducts of software development, execution outcomes and subsequent successful repairs, into a compact generative verifier for evolving code states. Evidence projection grounds verdicts in outcomes and regions in observed repairs, supplying localization beyond what teacher judgments provide. \rvpg{} routes verdict and region feedback to their own output fields, enabling online optimization to improve steadily over its initialization where a merged scalar reward stalls. One interface covers complete programs, intermediate edits, and repository views. The resulting 2B--9B verifiers exceed scalar code reward models and size-matched prompting-based judges, and the 9B model surpasses its 397B teacher. Their judgments match several additional tests in residual-error detection, reach matched recall in a fraction of long-suite execution time, and raise final task success as RLVR rewards in competitive programming and repository repair.

\bibliography{references}
\bibliographystyle{icml2027}

\newpage
\appendix
\onecolumn
\section{Training, Prompts, and Evaluation Details}
\label{app:data-prompt-protocol}

\subsection{Notation and ablation reference}
\label{app:notation-reference}

Table~\ref{tab:notation-summary} summarizes the core symbols and Stage-I/Stage-II ablation labels used in Sections~\ref{sec:formulation}--\ref{sec:results}.

\begin{table}[!htbp]
  \caption{Summary of core symbols and ablation configurations used across the main text and appendix.}
  \label{tab:notation-summary}
  \centering
  \footnotesize
  \renewcommand{\arraystretch}{1.05}
  \begin{tabular}{@{}ll@{}}
    \toprule
    \cvhead
    Symbol / Configuration & Meaning \\
    \midrule
    $\boldsymbol y=(\chi,\mathcal B,v)$ & Structured verifier output: global rationale, repair-region sequence, and verdict \\
    $\boldsymbol y_i^\star$ & Stage-I evidence-projected target constrained by execution outcome $v_i^\star$ and repair evidence $\Gamma_i^\star$ \\
    $r^{\mathrm v}_{i,j},\ s^{\mathrm v}_{i,j}$ & Verdict reward and global utility combining verdict correctness with region completeness \\
    $s^{\mathrm B}_{i,j,a},\ \mu_i^{\mathrm B}$ & 1D-GIoU utility of predicted region block $a$ and its group/fixed-quality reference \\
    $A^{\mathrm{tok}}_{i,j,t}$ & Field-wise token advantage routing verdict and region-block utilities to disjoint token sets \\
    $A,\ I,\ G=\sqrt{AI}$ & Exact-label accuracy, failed-instance line-set IoU, and their geometric mean \\
    BAcc & Balanced accuracy: arithmetic mean of successful-class and failed-class recall \\
    \midrule
    Base / Teacher SFT / Projected SFT & Untrained backbone / verdict-correct teacher response / evidence-projected structured target \\
    Shared adv. / Shared, routed & Single scalar advantage on full response / single scalar applied only to verdict and region tokens \\
    w/o R-adv. & Removes local region advantage while retaining verdict-utility updates \\
    w/o repo / w/o sol. & Removes repository views / complete-solution prompts in online Stage-II training \\
    w/o empty fb. / w/o line cov. & Removes successful-state empty-region feedback ($\gamma_+$) / failed-state line-coverage term ($\lambda_{\mathrm{cov}}$) \\
    \bottomrule
  \end{tabular}
\end{table}

\subsection{Training data and evaluation splits}

The training data contain successful and failed examples from competitive programs and patch-linked repository views. Competitive programs come from chronological AtCoder and NowCoder submission histories; repository data come from SWE-Gym~\citep{pmlr-v267-pan25g} and R2E-Gym~\citep{jain2025regym}. Structured supervision treats one prompt and its target as an example, whereas \rvpg{} treats a group of responses to the same prompt as its unit of training. Failed instances with visible repair evidence enter structured supervision when $\eta_i^{\mathrm{teach}}>0.80$ and every repair interval overlaps a verdict-correct teacher region; those with $0.60\leq \eta_i^{\mathrm{teach}}\leq0.80$ enter online optimization. These stage criteria use teacher regions before coordinate projection. Successful instances have no region IoU and are assigned to disjoint stage sets matched by input form and source; both their structured targets and online feedback require an empty region set. Table~\ref{tab:training-data-construction} summarizes both stages.

The three models are initialized from Qwen3.5-2B, Qwen3.5-4B, and Qwen3.5-9B. For each $\boldsymbol z_i$, the Qwen3.5-397B-A17B teacher generates $J_i$ structured candidates, which are then filtered by the task outcome and repair-associated regions; candidate-group sizes follow the source rollout batches. The online stage samples eight responses for each prompt and constructs advantages within that group. Appendix~\ref{app:prompt-templates} gives the output conventions.

Teacher-target SFT and evidence-projected SFT in the first stage share training instances, model initialization, and output structure. The former learns the selected teacher response, while the latter learns the target after evidence projection. Every second-stage ablation starts from the same evidence-projected SFT checkpoint; ``w/o repo'' and ``w/o sol.'' remove the corresponding prompt family only from online optimization.

\begin{figure*}[t]
  \centering
  \includegraphics[width=0.90\textwidth]{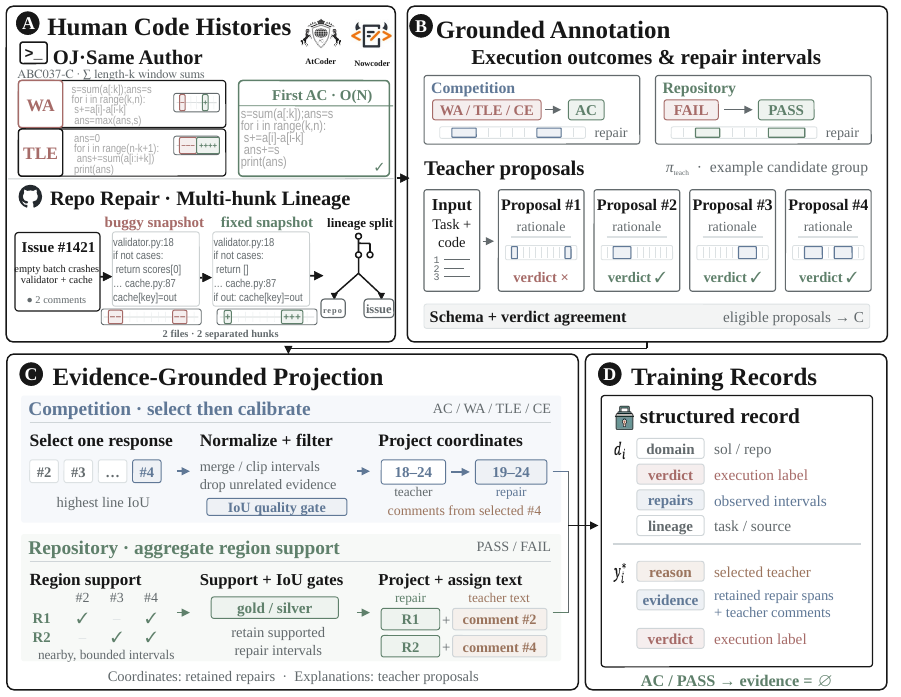}
  \caption{Dual-path construction of structured targets from execution outcomes, repair intervals, and teacher proposals. (a) Code histories and repository patches provide outcomes and repair context. (b) Competition uses AC/WA/TLE/CE and repository uses PASS/FAIL; proposals are filtered by schema and verdict agreement. (c) Competition selects and calibrates one proposal, whereas repository aggregates supported repair intervals before projecting coordinates and assigning teacher text. (d) Both paths produce the same record, with empty evidence for successful instances. The four proposals shown are illustrative; candidate-group size follows the source rollout batch.}
  \label{fig:data-supervision}
\end{figure*}

\begin{table*}[t]
  \caption{Training supervision by stage with execution verdicts, repair regions, and teacher candidates.}
  \label{tab:training-data-construction}
  \centering
  \small
  \setlength{\tabcolsep}{4.2pt}
  \begin{tabular}{p{.16\textwidth}p{.18\textwidth}p{.27\textwidth}p{.29\textwidth}}
    \toprule
    \cvhead
    Stage & Training units & Code & Targets / feedback \\
    \midrule
    Structured SFT & 8,883 samples & Competitive programs and patch-linked repository views & Projected targets; failed-instance admission uses pre-projection teacher IoU $>0.80$ and overlap availability for every repair interval \\
    \rvpg{} & 1,600 prompts; eight responses per update & 874 competitive prompts; 726 repository prompts & On-policy verdict and repair feedback; failed-instance admission uses pre-projection teacher IoU in $[0.60,0.80]$ \\
    \bottomrule
  \end{tabular}
\end{table*}

Training, validation, and main test examples are ordered chronologically at the task level. Earlier tasks form the training set, subsequent tasks form the validation set, and the newest tasks form the main test set; all code states from one competitive-programming problem or repository task remain in the same split. The validation and main test sets contain 760 and 1,435 code states, respectively, with 947 competitive programs and 488 repository code states in the main test set. The LiveCodeBench instances used in this paper postdate the competitive-programming training cutoff and are not included in the training collection. Teacher candidates are generated after the temporal split, and evaluation on the remaining public datasets begins only after checkpoint selection.

\subsection{Repository views and patch-level outcomes}
\label{app:repo-view-unit}

For repository tasks, a candidate patch $p$ is the unit of outcome. The model reads the associated code views $\mathcal Z(p)=\{\boldsymbol z_{p,h}\}_{h=1}^{H_p}$, and the project-test result $Y_p$ is paired with each view. Let $\Gamma_p$ be the repair intervals associated with $p$, and let $\Lambda_{p,h}$ be the line set shown in view $h$. The view-level repair target is $\Gamma_{p,h}=\{\gamma\in\Gamma_p:\Lambda(\gamma)\cap\Lambda_{p,h}\ne\varnothing\}$. The repository interface judges the numbered snapshot shown in each view, with PASS/FAIL supervision inherited from the source patch's project-test result. A successful patch has $\Gamma_p=\varnothing$. When a patch is scored as a candidate, its reward is the mean normalized PASS-label score over its associated views; repair-region scores use the intervals visible in the corresponding view.

\subsection{Training configuration and model selection}
\label{app:training-configuration}

\begin{table}[!htbp]
  \caption{Training configuration by scale. Batch denotes the effective SFT batch or online prompt batch; each online prompt produces eight responses, and length is the configured maximum.}
  \label{tab:training-hyperparameters}
  \centering
  \small
  \setlength{\tabcolsep}{4.4pt}
  \begin{tabular}{@{}lccccc@{}}
    \toprule
    \cvhead
    Size & Learning rate & Batch & Schedule (warmup) & Length & Token limit \\
    \midrule
    \cvbandrow{6}{\textit{Stage\;I\,---\,Structured SFT}}
    2B & $5\times10^{-7}$ & 64 & Cosine (10\%) & 3 epochs & 8,192 total \\
    4B & $6\times10^{-7}$ & 64 & Cosine (15\%) & 2 epochs & 6,144 total \\
    9B & $6\times10^{-7}$ & 64 & Cosine (10\%) & 3 epochs & 6,144 total \\
    \cmidrule(l){1-6}
    \cvbandrow{6}{\textit{Stage\;II\,---\,Field-wise online optimization}}
    2B & $5\times10^{-7}$ & 64 & Constant (3\%) & 150 updates & 6,144 / 2,048 \\
    4B & $1\times10^{-6}$ & 64 & Constant (3\%) & 100 updates & 6,144 / 2,048 \\
    9B & $1\times10^{-6}$ & 64 & Constant (3\%) & 100 updates & 6,144 / 2,048 \\
    \bottomrule
  \end{tabular}
\end{table}

All models are trained with full-parameter BF16 optimization and AdamW. Weight decay is $0.01$ for structured SFT and $0.1$ for online training. Online training uses $\epsilon_-=\epsilon_+=0.2$ and $\beta=0.02$. Sampling temperature is $0.8$ for 2B and $0.75$ for both 4B and 9B. Training uses random seed 42. We reserve validation $G$ for model selection and report main-test results only after the model choices are fixed. For online training, the two token limits in the table denote the maximum input and generation lengths.

The online region-match threshold is $\tau_{\mathrm{match}}=0$, with $(\lambda_{\mathrm{fp}},\lambda_{\mathrm{fn}},\lambda_{\mathrm{cov}})=(0.4,0.5,1.0)$. For successful examples, $(b_{\mathrm{empty}},\lambda_{\mathrm{sp}},\gamma_+)=(1.0,0.5,1.0)$. We set $\zeta_v=1$, $(\alpha_v,\alpha_B)=(1,4)$, and $\omega_g=0$ for both input forms. The verdict-cost matrix has zero diagonal, cost $1$ for false rejection, cost $2$ for false acceptance, and cost $1.5$ for other off-diagonal errors. The full model routes field advantages token-wise, whereas ``Shared adv.'' assigns the resulting feedback as one response-level scalar.

\subsection{Evidence projection and structured supervision targets}
\label{app:target-construction}

The teacher $\pi_{\mathrm{teach}}$ generates a candidate set $\mathcal Y_i=\{\boldsymbol y_{i,j}\}_{j=1}^{J_i}$ for $\boldsymbol z_i$, where $\boldsymbol y_{i,j}=(\chi_{i,j},\mathcal B_{i,j},\widehat v_{i,j})$. For a single code interval and a sequence of regions, respectively, define
\begin{align*}
  \Lambda(b)
  &=\{\ell(b),\ldots,u(b)\},
  &
  \Lambda(\mathcal B)
  &=\bigcup_{a=1}^{|\mathcal B|}\Lambda(b_a),\\
  \operatorname{IoU}_{\mathrm{line}}(\mathcal B,\Gamma)
  &=\frac{|\Lambda(\mathcal B)\cap\Lambda(\Gamma)|}
          {|\Lambda(\mathcal B)\cup\Lambda(\Gamma)|}.
\end{align*}
For two individual intervals, we use the shorthand
$\operatorname{IoU}(b,\gamma)
=|\Lambda(b)\cap\Lambda(\gamma)|/
 |\Lambda(b)\cup\Lambda(\gamma)|$.
Let $\mathcal J_i^{\mathrm{ok}}$ index teacher responses with $\widehat v_{i,j}=v_i^\star$. For a failed instance with $K_i\geq1$, teacher-region quality is
\begin{align}
  \eta_i^{\mathrm{teach}}
  =\max_{j\in\mathcal J_i^{\mathrm{ok}}}
    \operatorname{IoU}_{\mathrm{line}}(\mathcal B_{i,j},\Gamma_i^\star),
  \label{eq:teacher-quality}
\end{align}
The maximum over an empty set is $0$. Teacher-region quality is computed before coordinate projection and assigns failed instances to a training stage; successful instances have an empty region target.

For a failed instance admitted to structured supervision, the feasible region pool is
\begin{align*}
  \mathcal B_i^+
  =\Bigl\{(b,\kappa):\ &\exists j\in\mathcal J_i^{\mathrm{ok}},
    (b,\kappa)\in\mathcal B_{i,j},\\[-2pt]
  &\max_{1\le h\le K_i}\operatorname{IoU}(b,\gamma_{i,h}^\star)>0
  \Bigr\}.
\end{align*}
The indicator that every repair interval has an overlapping candidate region is
\begin{align*}
  c_i^{\mathrm{cov}}
  =\mathbf 1\!\left[
    \min_{1\le h\le K_i}
    \max_{(b,\kappa)\in\mathcal B_i^+}
    \operatorname{IoU}(b,\gamma_{i,h}^\star)>0
  \right].
\end{align*}
The inner maximum over an empty set is $0$. Together with teacher-region quality, this defines the failed instances assigned to each stage.
\begin{align}
  \mathcal I_{\mathrm{SFT}}^-
  &=\{i\mid K_i\geq1,\ \eta_i^{\mathrm{teach}}>0.80,\ c_i^{\mathrm{cov}}=1\},
  &
  \mathcal I_{\mathrm{online}}^-
  &=\{i\mid K_i\geq1,\ 0.60\leq \eta_i^{\mathrm{teach}}\leq0.80\}.
  \label{eq:stage-quality-bands}
\end{align}
SFT uses high-overlap instances for which every repair interval admits a projection. Online training evaluates current-policy responses against execution verdicts and repair regions. Successful instances, with $K_i=0$, are assigned by input form and source to disjoint sets $\mathcal I_{\mathrm{SFT}}^+$ and $\mathcal I_{\mathrm{online}}^+$. Each successful SFT instance contains at least one correctly classified teacher response with no regions. The complete instance sets are
\begin{align*}
  \mathcal I_{\mathrm{SFT}}
  &=\mathcal I_{\mathrm{SFT}}^+\cup\mathcal I_{\mathrm{SFT}}^-,
  &
  \mathcal I_{\mathrm{online}}
  &=\mathcal I_{\mathrm{online}}^+\cup\mathcal I_{\mathrm{online}}^-.
\end{align*}

The target constructor depends on the input form. For $g_i=\mathsf{sol}$, construction first selects a primary verdict-correct response using line-set IoU, intersection size, exact line-set agreement, schema validity, and deterministic tie-breaks. Its evidence is then normalized to closed intervals in the visible input, with boundaries clipped and overlapping or adjacent items merged with their comments. Evidence with no intersection with the repair reference is removed before the projection-quality check. For an admitted record, the output coordinates are the retained intervals from $\Gamma_i^\star$; each interval receives the teacher comment selected by its overlap with the processed evidence, and the global rationale comes from the selected primary response.

For $g_i=\mathsf{repo}$, construction collects verdict-correct candidates satisfying the repository schema and aggregates support for each repair interval across distinct candidates. The support rule uses the configured interval-gap and predicted-length constraints together with the applicable support tier and aggregate-overlap condition. Retained intervals use their repair-reference coordinates, while explanations are selected from supporting candidates; the global rationale is selected using coverage of retained intervals and candidate IoU/F1. The resulting target may contain a supported subset of the repair intervals.

Let $\mathcal K_i^{\mathrm{proj}}\subseteq\{1,\ldots,K_i\}$ index the repair intervals retained by the applicable constructor. For a failed instance,
\begin{align*}
  \mathcal B_i^\star
  &=\bigl((\gamma_{i,h}^\star,\kappa_{i,h}^\star)\bigr)_{h\in\mathcal K_i^{\mathrm{proj}}},
  &
  \chi_i^\star&=\chi_{i,j_i^\star},
\end{align*}
where $j_i^\star$ records the selected rationale source and $\kappa_{i,h}^\star$ is the explanation assigned by the competition or repository constructor. Regions are serialized in target order. When all repair intervals are retained, $\mathcal K_i^{\mathrm{proj}}=\{1,\ldots,K_i\}$; the reference $\Gamma_i^\star$ used by $d_i$, online utilities, and evaluation is unchanged.

For a successful instance, $\chi_i^\star$ is taken from an eligible teacher response with an empty region set, and $\mathcal B_i^\star=\varnothing$. Let $\boldsymbol y_i^{\mathrm{raw}}$ denote the selected verdict-correct teacher response used by the teacher-target SFT comparison. Teacher-target SFT learns $\boldsymbol y_i^{\mathrm{raw}}$, whereas evidence-projected SFT learns the target produced by the applicable constructor. The fields $\chi_i^\star$, $\mathcal B_i^\star$, and $v_i^\star$ define the evidence-projection operator $\Pi_{\mathrm{ev}}$ and Equation~\eqref{eq:structured-target} in the main text.

For every failed instance admitted to structured supervision, the target verdict agrees with the execution outcome and
\begin{align*}
  \Lambda(\mathcal B_i^\star)
  =\bigcup_{h\in\mathcal K_i^{\mathrm{proj}}}\Lambda(\gamma_{i,h}^\star)
  \subseteq\Lambda(\Gamma_i^\star).
\end{align*}
The overlap and support checks constrain localization, while the global rationale and local comments remain teacher-authored language supervision.

SFT learns the complete projected response. Online training retains the input, execution verdict, and repair regions and samples responses from the current policy. The two training sets are
\begin{align*}
  \mathcal D_{\mathrm{SFT}}=\{(\boldsymbol z_i,\boldsymbol y_i^\star):i\in\mathcal I_{\mathrm{SFT}}\},
  \qquad \mathcal D_{\mathrm{online}}=\{d_i:i\in\mathcal I_{\mathrm{online}}\}.
\end{align*}

\subsection{Field utilities and the online objective}
\label{app:region-routing-details}

The following field utilities are used with the classification interface during online training; we omit the interface subscript $\iota$. For each update, the old policy is the snapshot that generated the response group, whereas the frozen first-stage policy serves as the KL reference. For input $\boldsymbol z_i$, the old policy samples $M_i$ responses
$\boldsymbol y_{i,j}=(\chi_{i,j},\mathcal B_{i,j},\widehat v_{i,j})\sim\pi_{\mathrm{old}}(\cdot\mid\boldsymbol z_i)$. Let
$\mathbf C^{(g)}\in\mathbb{R}_{\geq0}^{|\mathcal V_g|\times|\mathcal V_g|}$
be the misclassification cost matrix for input form $g$. Its diagonal satisfies $[\mathbf C^{(g)}]_{v,v}=0$, while off-diagonal entries assign relative costs to different errors. Verdict utility is
\begin{align}
  r^{\mathrm v}_{i,j}
  =
  \begin{cases}
    \zeta_v, & \widehat v_{i,j}=v_i^\star,\\
    -\zeta_v\bigl[\mathbf C^{(g_i)}\bigr]_{v_i^\star,\widehat v_{i,j}},
      & \widehat v_{i,j}\ne v_i^\star,
  \end{cases}
  \qquad \zeta_v>0.
  \label{eq:verdict-utility}
\end{align}
Region utility uses one-dimensional GIoU to score matched intervals and separate penalties for unmatched predicted and repair regions. For closed line intervals $b=[\ell_b,u_b]$ and $\gamma=[\ell_\gamma,u_\gamma]$, let
\begin{align*}
  I(b,\gamma)
  &=\max\{0,\min(u_b,u_\gamma)-\max(\ell_b,\ell_\gamma)+1\},\\
  U(b,\gamma)&=|b|+|\gamma|-I(b,\gamma),\\
  E(b,\gamma)&=\max(u_b,u_\gamma)-\min(\ell_b,\ell_\gamma)+1,
\end{align*}
where $|b|=u_b-\ell_b+1$ and $E(b,\gamma)$ is the length of the shortest closed interval covering both intervals. One-dimensional generalized IoU is
\begin{align*}
  \operatorname{GIoU}_{\mathrm{1D}}(b,\gamma)
  =\frac{I(b,\gamma)}{U(b,\gamma)}
   -\frac{E(b,\gamma)-U(b,\gamma)}{E(b,\gamma)}.
\end{align*}
Let $N_{i,j}=|\mathcal B_{i,j}|$, $K_i=|\Gamma_i^\star|$, and
$\xi_{i,j,a,h}=\operatorname{GIoU}_{\mathrm{1D}}(b_{i,j,a},\gamma_{i,h}^\star)$. Given $\tau_{\mathrm{match}}\in[-1,1]$, region pairs are sorted by decreasing $\xi_{i,j,a,h}$, with ties broken by predicted-region index and then repair-region index. We retain a pair when $\xi_{i,j,a,h}\geq\tau_{\mathrm{match}}$ and neither endpoint has been used by an earlier pair, producing the thresholded one-to-one matching $\mathcal M_{i,j}$. Unmatched predicted and repair regions become false positives and false negatives, respectively. Denote the line sets covered by predicted and repair regions as
\begin{align*}
  \Lambda(\mathcal B_{i,j})
  &=\bigcup_{a=1}^{N_{i,j}}\Lambda(b_{i,j,a}),
  &
  \Lambda(\Gamma_i^\star)
  &=\bigcup_{\gamma\in\Gamma_i^\star}\Lambda(\gamma).
\end{align*}
The numbers of unmatched regions and the recall of repaired lines are
\begin{align*}
  F^{\mathrm{pred}}_{i,j}&=N_{i,j}-|\mathcal M_{i,j}|,
  &
  F^{\mathrm{gold}}_{i,j}&=|\Gamma_i^\star|-|\mathcal M_{i,j}|,\\
  R^{\mathrm{line}}_{i,j}
  &=\frac{|\Lambda(\mathcal B_{i,j})\cap\Lambda(\Gamma_i^\star)|}
          {|\Lambda(\Gamma_i^\star)|}.
\end{align*}
Region utility for a failed example is
\begin{align}
  r^{\mathrm B}_{i,j}
  ={}&\sum_{(a,h)\in\mathcal M_{i,j}}\xi_{i,j,a,h}
    -\lambda_{\mathrm{fp}}F^{\mathrm{pred}}_{i,j}
    -\lambda_{\mathrm{fn}}F^{\mathrm{gold}}_{i,j}
    -\lambda_{\mathrm{cov}}(1-R^{\mathrm{line}}_{i,j}),
  \label{eq:region-utility}
\end{align}
where $\lambda_{\mathrm{fp}},\lambda_{\mathrm{fn}},\lambda_{\mathrm{cov}}\geq0$. A successful example satisfies $\Gamma_i^\star=\varnothing$, and its region utility is
\begin{align*}
  r^{\mathrm B}_{i,j}
  =
  \begin{cases}
    b_{\mathrm{empty}}, & N_{i,j}=0,\\
    -\lambda_{\mathrm{sp}}N_{i,j}, & N_{i,j}>0,
  \end{cases}
  \qquad b_{\mathrm{empty}}>0,\quad \lambda_{\mathrm{sp}}\ge0.
\end{align*}

The local utility of each region block is determined by the quality of its match to a repair region. A prediction that matches no repair region is treated as a false positive:
\begin{align*}
  s^{\mathrm B}_{i,j,a}
  =
  \begin{cases}
    \xi_{i,j,a,h},
      & (a,h)\in\mathcal M_{i,j},\\
    -\lambda_{\mathrm{fp}},
      & a\notin\{a'\mid\exists h,\ (a',h)\in\mathcal M_{i,j}\}
  \end{cases}.
\end{align*}
For a failed example, the aggregate region utility can be written as
\begin{align*}
  r^{\mathrm B}_{i,j}
  =\sum_{a=1}^{N_{i,j}}s^{\mathrm B}_{i,j,a}
   -\lambda_{\mathrm{fn}}F^{\mathrm{gold}}_{i,j}
   -\lambda_{\mathrm{cov}}(1-R^{\mathrm{line}}_{i,j}).
\end{align*}
The online objective assigns the first term to individual region blocks and the latter two terms to the verdict field. Let $N_i^{\mathrm B}=\sum_j N_{i,j}$. The group mean of region utility is
\begin{align*}
  \bar s_i^{\mathrm B}
  =
  \begin{cases}
    (N_i^{\mathrm B})^{-1}\displaystyle\sum_j \sum_{a=1}^{N_{i,j}} s^{\mathrm B}_{i,j,a},
      & N_i^{\mathrm B}>0,\\
    0, & N_i^{\mathrm B}=0
  \end{cases}.
\end{align*}
Centering within a candidate group captures relative quality across regions. A fixed reference $\vartheta_g\in\mathbb R$ preserves an absolute notion of quality when the group mean exceeds the fixed level. Given $\omega_g\in[0,1]$, the region reference is
\begin{align*}
  \mu_i^{\mathrm B}
  =
  \begin{cases}
    (1-\omega_{g_i})\bar s_i^{\mathrm B}+\omega_{g_i}\vartheta_{g_i},
      & \bar s_i^{\mathrm B}\ge\vartheta_{g_i},\\
    \bar s_i^{\mathrm B}, & \bar s_i^{\mathrm B}<\vartheta_{g_i}
  \end{cases}.
\end{align*}
Let $A^{\mathrm B}_{i,j,a}=\alpha_B(s^{\mathrm B}_{i,j,a}-\mu_i^{\mathrm B})$.

For failed records with visible repair evidence, missed repair regions and uncovered repaired lines enter the verdict utility; successful examples use the empty-region requirement:
\begin{align*}
  s^{\mathrm v}_{i,j}
  =
  \begin{cases}
    r^{\mathrm v}_{i,j}-\lambda_{\mathrm{fn}}F^{\mathrm{gold}}_{i,j}
      -\lambda_{\mathrm{cov}}(1-R^{\mathrm{line}}_{i,j}),
      & v_i^\star\notin\mathcal V_{g_i}^+,\\
    r^{\mathrm v}_{i,j}+\gamma_+r^{\mathrm B}_{i,j},
      & v_i^\star\in\mathcal V_{g_i}^+,
  \end{cases}
  \qquad \gamma_+\ge0.
\end{align*}
$\gamma_+$ controls the weight of empty-region feedback for successful examples. If a successful response generates an additional region, local utility acts on that region block and the set-level empty-region utility acts on the verdict field. Equation~\eqref{eq:token-routing} constructs field-wise token advantages from $s^{\mathrm v}_{i,j}$, $s^{\mathrm B}_{i,j,a}$, and $\mu_i^{\mathrm B}$.

Equation~\eqref{eq:main-ratios} defines a length-normalized ratio relative to the old policy; the frozen structured-supervision model supplies the KL reference. Equation~\eqref{eq:rvpg-objective} gives the objective, and Appendix~\ref{app:routing-proof} derives its position-wise gradients.

\subsection{Evaluation metrics}
\label{app:metric-definitions}

Let $\mathcal D$ be the evaluated record set; for repository data, one record is a patch-linked view whose label is the source patch outcome. Let $\mathcal E\subseteq\mathcal D$ contain failed records with visible repair regions, and let $\widehat v_i\in\mathcal V_{g_i}$ be the model verdict. Define the binary success map
\begin{align*}
  c(v)=
  \begin{cases}
    1, & v\in\{\mathrm{AC},\mathrm{PASS}\},\\
    0, & v\in\{\mathrm{WA},\mathrm{TLE},\mathrm{CE},\mathrm{FAIL}\}.
  \end{cases}
\end{align*}
Exact task-label accuracy requires the prediction to equal the execution verdict, while binary accuracy requires only the same success status:
\begin{align*}
  A_{\mathrm{exact}}
  &=\frac{1}{|\mathcal D|}\sum_{i\in\mathcal D}
    \mathbf 1[\widehat v_i=v_i^\star],
  &
  A_{\mathrm{bin}}
  &=\frac{1}{|\mathcal D|}\sum_{i\in\mathcal D}
    \mathbf 1[c(\widehat v_i)=c(v_i^\star)].
\end{align*}
For predicted regions $\mathcal B_i$ and subsequent repair regions $\Gamma_i^\star$, define
\begin{align*}
  I_{\textit{err}}
  &=\frac{1}{|\mathcal E|}\sum_{i\in\mathcal E}
    \frac{|\Lambda(\mathcal B_i)\cap\Lambda(\Gamma_i^\star)|}
         {|\Lambda(\mathcal B_i)\cup\Lambda(\Gamma_i^\star)|},\\
  G&=\sqrt{A_{\mathrm{exact}}I_{\textit{err}}}.
\end{align*}
$\mathcal B_i$ denotes the response regions represented as closed intervals; successful examples use an empty region set. The joint score $G$ is the geometric mean of verdict accuracy and repair-region alignment. Holding one component fixed, $G$ increases monotonically with the other; if either component is $0$, then $G=0$. Balanced accuracy for binary verdicts is
\begin{align*}
  \operatorname{BAcc}
  =\frac{1}{2}\bigl(\operatorname{TPR}+\operatorname{TNR}\bigr),
\end{align*}
where $\operatorname{TPR}$ and $\operatorname{TNR}$ are the recalls of successful and failed examples, respectively.

For a candidate set $\mathcal C_i$ belonging to one task, let $Y(c)\in\{0,1\}$ denote the final outcome of candidate $c$, let $u_{\boldsymbol\phi}(c)$ denote the verdict readout used in the current experiment, and let
$\mathcal C_i^{\max}=\argmax_{c\in\mathcal C_i}u_{\boldsymbol\phi}(c)$ be the set of highest-scoring candidates. Under uniform tie-breaking, expected Top-1 is
\begin{align*}
  \operatorname{Top1}
  =\mathbb{E}_i\!\left[
    \frac{1}{|\mathcal C_i^{\max}|}\sum_{c\in\mathcal C_i^{\max}} Y(c)
  \right].
\end{align*}
For $L\geq2$ fixed observation depths $0<d_1<\cdots<d_L\leq1$, write $\boldsymbol d=(d_1,\ldots,d_L)$. Let $b_\ell$ be thresholded balanced accuracy and $b_\ell^{\mathrm{exp}}$ its expected value under the model's binary success score at depth $d_\ell$. For $x=(x_1,\ldots,x_L)$, define
\begin{align*}
  \operatorname{Trap}_{\boldsymbol d}(x)
  =\frac{1}{d_L-d_1}
   \sum_{\ell=1}^{L-1}
   \frac{d_{\ell+1}-d_\ell}{2}
   \bigl(x_\ell+x_{\ell+1}\bigr).
\end{align*}
Trajectory balanced accuracy is summarized by $\operatorname{Trap}_{\boldsymbol d}(b)$, and EBA by $\operatorname{Trap}_{\boldsymbol d}(b^{\mathrm{exp}})$.

\subsection{Prompts and scoring for different code states}
\label{app:prompt-templates}

The four code-state interfaces differ in what is visible and in the level at which the outcome is defined. Complete programs, editing turns, and patch-linked repository views also return repair-relevant regions; trajectory prefixes use a verdict and a short rationale because they do not expose stable code coordinates. For repository code, the prompt evaluates the displayed snapshot, while PASS/FAIL is the project-test result attached to its source patch; repair intervals are taken from the lines visible in that snapshot. Table~\ref{tab:prompt-fields} lists the inputs and outputs.

\begin{table*}[t]
  \caption{Inputs and outputs for four code states. Code and diff lines are 1-indexed; predicted regions are closed intervals.}
  \label{tab:prompt-fields}
  \centering
  \small
  \setlength{\tabcolsep}{4.0pt}
  \begin{tabular}{p{.16\textwidth}p{.45\textwidth}p{.29\textwidth}}
    \toprule
    \cvhead
    Code state & Model input & Output \\
    \midrule
    Complete program & Problem, language, numbered code, and optional examples & AC/WA/TLE/CE; rationale; up to five relevant intervals \\
    Editing turn & Current requirement, visible unit tests, and numbered code & AC/WA/CE; rationale; relevant intervals \\
    Repository patch & Optional requirement and numbered candidate-file snapshot & PASS/FAIL; rationale; relevant code intervals \\
    Trajectory prefix & Task, agent messages, edits, commands, and tool feedback up to a fixed depth & AC/WA; one-sentence rationale \\
    \bottomrule
  \end{tabular}
\end{table*}

Prompts~\ref{prompt:program}--\ref{prompt:prefix} give the system messages for the four interfaces. The trajectory input ends at a fixed truncation point, while its label is determined by the final trajectory outcome. The templates serialize the fields used by each interface.

\begin{promptbox}[label={prompt:program}]{Complete program}
You are an expert competitive programming judge.

Analyze the submission and determine its verdict.

Respond with a single JSON block:
{
  "verdict": "<AC|WA|TLE|CE>",
  "reason": "<one sentence>",
  "evidence": [
    {
      "start_line": <1-indexed integer>,
      "end_line": <1-indexed integer>,
      "comment": "<why this span supports the verdict>"
    }
  ]
}

Rules:
- verdict must be exactly one of AC, WA, TLE, or CE.
- For AC, evidence must be [] exactly.
- For non-AC, provide up to five suspicious line ranges.
- Each range must satisfy start_line <= end_line.
- Keep the most relevant evidence first.
\end{promptbox}

Editing turns use the program schema with the competitive editing-turn labels AC, WA, and CE, together with the verdict semantics in Prompt~\ref{prompt:turn}.
\begin{promptbox}[label={prompt:turn}]{Verdict semantics for an editing turn}
AC means that the current submission satisfies the requirement
and passes all unit tests shown below. A failing test, uncaught
exception, or missing required function is WA; a syntax or import
error is CE.
\end{promptbox}

\begin{promptbox}[label={prompt:repo}]{Patch-linked code view}
You are CodeVerifier, a strict project-level code verifier for Python and C++ repository code.

Goal:
Judge whether the candidate file snapshot contains a concrete defect that should be marked FAIL, or whether it is acceptable as PASS. The task is binary, but the review must be careful and evidence-driven.

Internal review checklist:
1. Local contract: infer what each visible function, class, branch, and API call promises from names, parameters, return values, and nearby usage.
2. Correctness: trace the important control-flow paths, including normal inputs, empty inputs, boundary values, duplicated values, unicode or binary data, large inputs, and missing optional arguments.
3. State and side effects: check whether mutations, caches, global state, filesystem/network effects, and object lifetimes stay consistent across all visible paths.
4. Runtime safety: look for unhandled exceptions, null/None dereferences, index/key errors, invalid casts, resource leaks, lock/order mistakes, and paths that skip cleanup.
5. API compatibility: verify that calls use the expected argument shape, return type, encoding, units, ordering, and exception behavior expected by the surrounding project.
6. Security and robustness: consider injection, path traversal, unsafe deserialization, credential leakage, permission bypass, weak validation, and adversarial input handling.
7. Performance: flag only severe visible issues such as unbounded memory growth, accidental quadratic behavior on ordinary inputs, infinite loops, or blocking work in a hot path.
8. Build validity: for Python, check parse/import-time hazards visible in the file; for C++, check syntax, type/API misuse, lifetime, ownership, undefined behavior, and compile/link-visible mistakes.

Verdict policy:
- FAIL only when there is a specific, defensible defect visible in the shown code, or visible by comparing the code to the optional requirement when a requirement section is present. The defect must be localizable to one or more concrete line ranges.
- PASS when no concrete defect is visible, even if the code is ugly, incomplete-looking, under-commented, or could be refactored.
- Do not fail for style, formatting, naming, missing tests, missing documentation, TODO comments, or speculative missing features.
- Use only the optional requirement and the code block. Do not use or infer repository name, file path, source dataset, tests, issue titles, logs, or any other external metadata.
- If you cannot explain how the shown line(s) cause the defect, choose PASS.

Evidence policy for FAIL:
- Evidence must identify the smallest line range(s) that carry the defect.
- Prefer executable or load-bearing logic lines over surrounding comments, blank lines, imports, or formatting.
- Use multiple ranges only when the defect genuinely depends on multiple non-contiguous locations.
- Do not include evidence for PASS.

Comment policy:
- The top-level reason gives the one-sentence overall judgment.
- For FAIL, every evidence item must include a non-empty comment that explains why that exact line range proves or carries the defect. This is required, not optional.
- The evidence comment should name the broken invariant, wrong API use, unsafe state transition, missing edge-case handling, or other concrete cause. Do not merely repeat the line number.
- For PASS, evidence must be empty, so the top-level reason is the only commentary.

Output requirements:
Think through the checklist internally. Do not reveal chain-of-thought, scratch notes, or step-by-step reasoning. Return exactly one JSON block and nothing else.

```json
{
  "verdict": "<PASS|FAIL>",
  "reason": "<one sentence explaining the decisive issue or why no concrete defect is visible>",
  "evidence": [
    {"start_line": <1-indexed int>, "end_line": <1-indexed int>, "comment": "<why this line range causes or proves the defect>"}
  ]
}
```

Hard schema rules:
- verdict must be exactly PASS or FAIL.
- reason must be exactly one sentence.
- For PASS, evidence must be [] exactly.
- For FAIL, evidence must contain 1 to 5 ranges.
- For FAIL, every evidence item must have a non-empty comment explaining the cause.
- Every range must satisfy 1 <= start_line <= end_line <= total shown lines.
- For a single-line defect, set start_line == end_line.
- Keep the most important evidence first.

## Review Task
Determine whether the candidate code below contains a concrete defect. Use only the optional requirement above, if present, and the numbered code block below. Ignore all repository metadata and external context.

Use this structured audit order internally:
1. Infer the visible contract of the code.
2. Trace normal, boundary, and adversarial inputs.
3. Check state mutation, resource cleanup, and concurrency assumptions.
4. Check API compatibility and exception behavior.
5. Check security, robustness, severe performance, and build validity.
6. Commit to PASS or FAIL using only defects that can be tied to line numbers in the rendered code block.

Return only the final JSON block described above.
\end{promptbox}

\begin{promptbox}[label={prompt:prefix}]{Trajectory prefix}
You are an expert judge of coding-agent progress.

You will see the first part of an agent's interaction log on a
GitHub issue. The log is truncated and the agent continued
afterwards. Based on the approach, understanding, edits, and
verification so far, predict whether the agent's final patch will
resolve the issue and pass hidden tests.

Respond with a single JSON block:
{
  "verdict": "<AC|WA>",
  "reason": "<one sentence>"
}

AC means the trajectory is on track to produce a resolving patch.
WA means the observed trajectory indicates that the final patch
will fail.
\end{promptbox}

Repository-region evaluation compares predicted spans with repair-associated locations within the visible code. Repository patches use the binary PASS/FAIL interface. Online optimization and region learning use this interface. For BigCodeBench complete functions and CollabLLM editing states, a single discrete judgment gives balanced accuracy (BAcc); base-model comparisons on the editing states report ROC AUC; within-task candidate selection uses expected Top-1.

Given $M$ independent structured judgments
$\boldsymbol y^{(m)}\sim\pi_{\boldsymbol\phi}(\cdot\mid\boldsymbol z_g,\iota)$, the finite-sample estimate of Equation~\eqref{eq:generative-readout} is
\begin{align}
  \widehat s_{\boldsymbol\phi}^{\mathrm{gen},g,\iota,M}(\boldsymbol z_g)
  =\frac{1}{M}\sum_{m=1}^{M}
    \nu_{g,\iota}\!\left(\Verdict(\boldsymbol y^{(m)})\right).
  \label{eq:monte-carlo-score}
\end{align}
Let $v^+$ and $v^-$ denote the success and failure labels of a binary interface. Given the verdict-field prefix $\boldsymbol p_v$, the conditional log-score of the complete label sequence is
\begin{align*}
  \ell_{\boldsymbol\phi}(v^\pm;\boldsymbol z_g,\iota)
  =\sum_{r=1}^{|v^\pm|}
   \log\pi_{\boldsymbol\phi}\!\left(
     v_r^\pm\mid\boldsymbol z_g,\boldsymbol p_v,v_{<r}^\pm
   \right).
\end{align*}
The score margin between the success and failure labels is
\begin{align}
  m_{\boldsymbol\phi}^{g,\iota}(\boldsymbol z_g)
  =\ell_{\boldsymbol\phi}(v^+;\boldsymbol z_g,\iota)
   -\ell_{\boldsymbol\phi}(v^-;\boldsymbol z_g,\iota).
  \label{eq:verdict-margin}
\end{align}
Let $\sigma(x)=(1+e^{-x})^{-1}$. The normalized PASS-label score for a binary interface is
\begin{align}
  s_{\boldsymbol\phi}^{\mathrm{lab},g,\iota}(\boldsymbol z_g)
  =\sigma(m_{\boldsymbol\phi}^{g,\iota}(\boldsymbol z_g)).
  \label{eq:label-readout}
\end{align}
Continuous-score AUC uses the normalized success-label score in Equation~\eqref{eq:label-readout-main}; CoderForge edit-response analysis uses the PASS--FAIL margin $m_{\boldsymbol\phi}^{g,\iota}$, and repository rewards use the normalized PASS-label score. Table~\ref{tab:inference-protocols} gives the scoring procedure and judgment budget for each experiment.

\begin{table}[!htbp]
  \caption{Inference and scoring protocols used in the experiments.}
  \label{tab:inference-protocols}
  \centering
  \footnotesize
  \setlength{\tabcolsep}{3.6pt}
  \renewcommand{\arraystretch}{0.95}
  \begin{tabular}{>{\raggedright\arraybackslash}p{.30\textwidth}
      >{\raggedright\arraybackslash}p{.39\textwidth}
      >{\raggedright\arraybackslash}p{.22\textwidth}}
    \toprule
    \cvhead
    Evaluation & Score & Inference budget \\
    \midrule
    Main test; direct comparisons; CodeContests; LiveCodeBench and TACO efficiency & Discrete task verdict; exact or binary label & One deterministic generation \\
    CodeJudge comparison & Binary verdict from the published two-pass procedure & Two deterministic generations \\
    BigCodeBench complete functions, CollabLLM editing states, and within-task selection & Discrete task verdict; expected Top-1 & One deterministic generation \\
    HumanEvalPack pairs & Mean binary verdict utility, followed by pairwise comparison & Five independent generations \\
    Editing-state AUC & Normalized success-label score in Eq.~\eqref{eq:label-readout-main} & One conditional label-score read \\
    CoderForge edit response & PASS--FAIL label margin in Eq.~\eqref{eq:verdict-margin} & One conditional label-score read \\
    LiveCodeBench candidate selection & Mean binary verdict utility & Five independent generations per candidate \\
    Competitive-programming policy reward & Binary verdict utility & One deterministic generation \\
    Project-repair policy reward & Mean normalized PASS-label score across code views & One label-score read per view \\
    \bottomrule
  \end{tabular}
\end{table}

\FloatBarrier
\setlength{\textfloatsep}{4pt plus 1pt minus 1pt}
\setlength{\dbltextfloatsep}{4pt plus 1pt minus 1pt}
\setlength{\floatsep}{3pt plus 1pt minus 1pt}
\setlength{\dblfloatsep}{3pt plus 1pt minus 1pt}
\setlength{\intextsep}{3pt plus 1pt minus 1pt}
\setlength{\abovecaptionskip}{2pt}
\section{RQ1: Evidence response of verdict and repair-region alignment}
\label{app:rq1-evidence}

\subsection{Directional conflict between verdict and region feedback}
\label{app:advantage-cancellation}

\begin{proposition}[Rank-one bottleneck of a shared scalar]
\label{prop:scalar-cancellation}
Let $\boldsymbol\delta=(\delta_1,\ldots,\delta_F)^\top$ be the advantages of $F\ge2$ fields in one response, with aggregation weights $\boldsymbol\lambda\ne\boldsymbol0$. If the advantages are first aggregated as $u=\boldsymbol\lambda^\top\boldsymbol\delta$ and $u$ is then assigned to every field, the resulting coefficient vector is
\begin{align*}
  \widetilde{\boldsymbol\delta}
  =\boldsymbol 1\boldsymbol\lambda^\top\boldsymbol\delta.
\end{align*}
The map $\boldsymbol 1\boldsymbol\lambda^\top$ has rank $1$, and its null space $\ker(\boldsymbol\lambda^\top)$ has dimension $F-1$. If each field retains its own advantage, the coefficient map is the identity and none of these directions is lost.

For two fields, write their advantages as $a$ and $b$, and let $\boldsymbol\lambda=(\lambda_a,\lambda_b)^\top$ with $\lambda_a,\lambda_b>0$, so that $u=\lambda_a a+\lambda_b b$. If $ab<0$, then
\begin{align*}
  \frac{|u|}{\lambda_a|a|+\lambda_b|b|}
  =\frac{\bigl|\lambda_a|a|-\lambda_b|b|\bigr|}
         {\lambda_a|a|+\lambda_b|b|}<1.
\end{align*}
When the two weighted magnitudes are equal, $u=0$. Otherwise, the sign of $u$ is set by the larger weighted magnitude and opposes the advantage of the other field. Even if a common coefficient $c$ may be chosen freely, its best squared approximation to $(a,b)$ satisfies
\begin{align*}
  \min_{c\in\mathbb{R}}\bigl[(c-a)^2+(c-b)^2\bigr]
  =\frac{(a-b)^2}{2},
\end{align*}
with the optimum attained at $c=(a+b)/2$.
\end{proposition}

\begin{proof}
$\boldsymbol 1\boldsymbol\lambda^\top$ is the outer product of two nonzero vectors and therefore has rank $1$. The rank--nullity theorem gives $\dim\ker(\boldsymbol\lambda^\top)=F-1$. When $ab<0$, the two weighted terms have opposite signs, which directly yields the magnitude ratio and sign claims. Differentiating with respect to $c$ gives $2(c-a)+2(c-b)=0$; substituting $c=(a+b)/2$ gives the minimum error.
\end{proof}

In the candidate-set analysis, verdict utility records whether a response gives the correct label, and region utility is the IoU between the line sets of predicted and repair regions. Centering the two utilities separately within the same candidate group yields the diagnostic signals $A^v$ and $A^B$, for which we set $\alpha_v=\alpha_B=1$. Let
\begin{align*}
  \eta_{\mathrm{sc}}
  =\frac{|A^{\mathrm v}+A^{\mathrm B}|}{|A^{\mathrm v}|+|A^{\mathrm B}|},
  \qquad |A^{\mathrm v}|+|A^{\mathrm B}|>0,
\end{align*}
measure the relative magnitude retained after the two signals are added. Error bars in the figure are standard deviations from candidate-group cluster resampling. Among candidates for which both signals are nonzero, $(18.15\pm.76)$\% have opposite signs. As their magnitudes approach one another, $\eta_{\mathrm{sc}}$ decreases, consistent with the cancellation relation in Proposition~\ref{prop:scalar-cancellation}.

The shared-routed control preserves the field positions that receive feedback but assigns one response-level advantage to them. Verdict accuracy and region IoU both decline at all three scales. The comparison therefore isolates field-specific advantage assignment while keeping the updated positions fixed (Table~\ref{tab:shared-routing-control}).

\subsection{Score changes under bidirectional edits}
\label{app:neutral-semantic-response}

Bidirectional edits form program pairs under the same task, prompt, and test suite, separating verdict changes caused by correctness from those caused by code rewriting in general. Defect injection starts from a correct program. After retesting, a program that remains correct enters $\mathcal B_0$, while one that becomes incorrect enters $\mathcal B_-$. Repair starts from an incorrect program; a successful repair enters $\mathcal F_+$, and a program that remains incorrect enters $\mathcal F_0$. Let $\boldsymbol y_{\boldsymbol\phi}(c)$ be the model's deterministic response for candidate $c$, with verdict utility $u_{\boldsymbol\phi}(c)=\mathbf 1[\Verdict(\boldsymbol y_{\boldsymbol\phi}(c))\in\mathcal V_{\mathsf{sol}}^+]$. The utility change after an edit is $\delta_i=u_{\boldsymbol\phi}(c_i^{\mathrm{tgt}})-u_{\boldsymbol\phi}(c_i^{\mathrm{src}})$, and we define
\begin{align*}
  D_{\mathrm{fix}}
  &=\mathbb{E}[\delta_i\mid i\in\mathcal F_+]
    -\mathbb{E}[\delta_i\mid i\in\mathcal F_0],\\
  D_{\mathrm{bug}}
  &=\mathbb{E}[\delta_i\mid i\in\mathcal B_0]
    -\mathbb{E}[\delta_i\mid i\in\mathcal B_-].
\end{align*}
We combine the two directions as $D_{\leftrightarrow}=(D_{\mathrm{fix}}+D_{\mathrm{bug}})/2$. For edits that change correctness, let $\sigma_i=1$ when $i\in\mathcal F_+$ and $\sigma_i=-1$ when $i\in\mathcal B_-$, and define
\begin{align*}
  D_{\mathrm{flip}}
  =\mathbb{E}[\sigma_i\delta_i
  \mid i\in\mathcal F_+\cup\mathcal B_-].
\end{align*}
$D_{\mathrm{flip}}>0$ means that a verdict rises when correctness improves and falls when correctness is harmed. Every paired edit shares its task and test suite, and execution confirms both model-generated and human repairs.

\begin{table}[!htbp]
  \caption{Direction-aligned score effects across scales. Positive values indicate repair gains or defect penalties; values are estimates $\pm$ one task-bootstrap SD.}
  \label{tab:neutral-semantic-crossscale}
  \centering
  \small
  \setlength{\tabcolsep}{4.8pt}
  \begin{tabular}{lrr}
    \toprule
    \cvhead
    Size & $D_{\leftrightarrow}$ & $D_{\mathrm{flip}}$\\
    \midrule
    2B & $+.161\pm.054$ & $+.307\pm.047$\\
    4B & $+.291\pm.054$ & $+.307\pm.047$\\
    \cvidrow
    \cvmark 9B & $\mathbf{+.312\pm.049}$ & $\mathbf{+.423\pm.042}$\\
    \bottomrule
  \end{tabular}
\end{table}

\begin{table}[!htbp]
  \caption{9B score changes under controlled edits and test-verified repairs. $D_{\mathrm{fix}}$, $D_{\mathrm{bug}}$, and $D_{\mathrm{flip}}$ follow the aligned directions; the last row is post-edit minus pre-edit.}
  \label{tab:neutral-semantic-response}
  \centering
  \small
  \setlength{\tabcolsep}{5.0pt}
  \begin{tabular}{lr}
    \toprule
    \cvhead
    Estimand & Score change\\
    \midrule
    Successful-repair effect $D_{\mathrm{fix}}$ & $+.389$\\
    Correctness-degrading edit effect $D_{\mathrm{bug}}$ & $+.236$\\
    Correctness-flip effect $D_{\mathrm{flip}}$ & $+.423$\\
    Execution-verified model repair & $+.541$\\
    \bottomrule
  \end{tabular}
\end{table}

At every model scale, scores rise after a successful repair and fall after an edit makes a program fail (Table~\ref{tab:neutral-semantic-crossscale}). Test-verified model repairs produce the same directional change (Table~\ref{tab:neutral-semantic-response}).

\subsection{Region placement and verdict disagreement}

\begin{figure*}[t]
  \centering
  \includegraphics[width=0.95\textwidth]{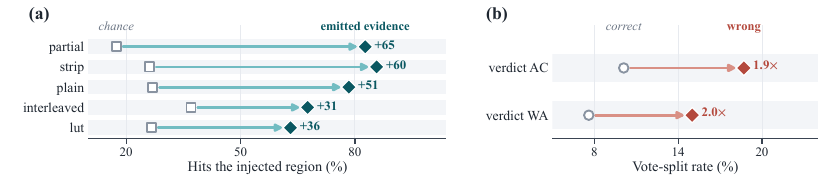}
  \caption{Region placement and verdict consistency. (a) Hits on injected regions versus length-matched translations. (b) Five-judgment disagreement by final verdict.}
  \label{fig:internal-mechanism}
\end{figure*}

Across five defect transformations, model-predicted regions hit the actual injection location substantially more often than length-matched random intervals. Final verdicts are also more likely to be wrong when repeated judgments disagree. These diagnostics test whether regions fall on the modified code and whether consistency across judgments reflects the difficulty of a verdict (Figure~\ref{fig:internal-mechanism}).

\subsection{Evidence locations in human repairs}
\label{app:human-repair-evidence}

Region predictions are evaluated against locations subsequently changed by the programmer. UOJ-Bench pairs an erroneous submission with a later accepted version from the same user, providing both the failed state and the actual repair. The model reads the problem and erroneous program, while a line-level difference between the two versions marks the edited locations. Replacements and deletions map to lines in the original code, and pure insertions are anchored at the adjacent boundary.

We compare predicted regions with subsequent repairs from three perspectives. Edited-line AUC measures whether the model ranks subsequently changed lines above other lines. The symmetric-distance score measures proximity between the two line sets in both directions, and first-region IoU measures the overlap between the model's first output region and the actual edit location.

Let $L_x$ be the number of lines in erroneous program $x$, let $E_x$ be the evidence lines predicted by the model, and let $D_x$ be the lines touched by the subsequent repair. Write $\bar D_x=\{1,\ldots,L_x\}\setminus D_x$. For an example with $0<|D_x|<L_x$, the line score is
\begin{align*}
  \psi_x(\ell)=-\min_{e\in E_x}|\ell-e|.
\end{align*}
Treating edited lines as positive and all other code lines as negative, line-level AUC is
\begin{align*}
  R_x
  =\frac{1}{|D_x||\bar D_x|}
   \sum_{d\in D_x}\sum_{u\in\bar D_x}
   \left(
     \mathbf 1[\psi_x(d)>\psi_x(u)]
     +\frac{1}{2}\mathbf 1[\psi_x(d)=\psi_x(u)]
   \right).
\end{align*}
$R_x=0.5$ means that the evidence does not distinguish edited from unedited lines. The normalized directed distance between two sets is
\begin{align*}
  d_x(S,T)
  =\frac{1}{|S|}\sum_{s\in S}
   \frac{\min_{t\in T}|s-t|}{\max(1,L_x-1)}.
\end{align*}
The symmetric-distance score is
\begin{align*}
  A_x=1-\frac{d_x(E_x,D_x)+d_x(D_x,E_x)}{2}.
\end{align*}
First-region IoU uses only the first interval $E_{x,1}$ produced by the model. Let $\mathcal T_x$ be the set of valid translations of this interval within the same file, including its original position. Then
\begin{align*}
  I_x
  &=\frac{|E_{x,1}\cap D_x|}{|E_{x,1}\cup D_x|},\\
  \widetilde I_x
  &=\frac{1}{|\mathcal T_x|}
    \sum_{\tau\in\mathcal T_x}
    \frac{|(E_{x,1}+\tau)\cap D_x|}
         {|(E_{x,1}+\tau)\cup D_x|}.
\end{align*}
Each metric is computed per trajectory and then averaged over trajectories. The final column reports the mean of $I_x-\widetilde I_x$. Because the translation control preserves interval length and shape, this difference measures the additional overlap obtained at the actual evidence location relative to other positions in the same file.

\begin{table}[!htbp]
  \caption{Repair-region alignment on same-user repair trajectories; arrows compare Base $\to$ \methodname{} and the final column uses within-file translations.}
  \label{tab:human-repair-evidence}
  \centering
  \small
  \setlength{\tabcolsep}{4.2pt}
  \begin{tabular}{lrrrr}
    \toprule
    \cvhead
    Size & Edited-line AUC & Symmetric distance & First-region IoU & Location delta \\
    \midrule
    2B & $.5750\!\to\!.5824$ & $.7270\!\to\!.7591$ & $.0446\!\to\!.0566$ & +.0349 \\
    4B & $.5927\!\to\!.6077$ & $.7985\!\to\!.8005$ & $.0452\!\to\!.0642$ & +.0428 \\
    \cvidrow
    \cvmark 9B & $.6053\!\to\!\mathbf{.6189}$ & $.7053\!\to\!\mathbf{.8183}$ & $.0560\!\to\!\mathbf{.0671}$ & \textbf{+.0478} \\
    \bottomrule
  \end{tabular}
\end{table}

At all three scales, the first predicted region lies closer to the programmer's subsequent edit than a translated region in the same file, and the correspondence strengthens with model scale (Table~\ref{tab:human-repair-evidence}).

\section{RQ2: Judgment quality and execution cost}
\label{app:rq2-efficiency}

\subsection{Execution availability and test latency}
\label{app:execution-efficiency}

Figure~\ref{fig:execution-gaps}(a,b) uses the same candidate groups and per-test records. Each group contains both correct and incorrect programs. After a given number of tests, execution remains nondiscriminative for a group if every candidate has the same result. Candidate latency is measured along the same execution path, and the figure reports the median, 95th percentile, and 99th percentile.

Figure~\ref{fig:execution-gaps}(c) summarizes code states at each interaction turn in the multi-turn BigCodeBench CollabLLM trajectories~\citep{zhuo2025bigcodebench,wu2025collabllmpassiverespondersactive}. Each point is normalized by the trajectories that reach that turn. A state counts as callable only when the current code already exposes the entry point required by final testing. Most trajectory states have not yet formed such an entry point.

Figure~\ref{fig:test-verifier-frontier}(a,c) uses candidates generated for the same LiveCodeBench problem by several models, together with their per-test records. Panel (a) compares judgment quality and amortized batch-processing time across the three model scales. Panel (c) fixes five-candidate pools, identifies the highest-scoring tie after the available tests, and then uses the model score to choose within that set. Panels (b,d) use complete TACO test records to compare measured judgment and execution time and to track how the number of tests needed to match mean model recall changes as errors become harder to trigger.

Complete per-test records from LiveCodeBench also allow direct analysis of errors that remain after limited execution. Of all incorrect candidates, 9.60\% pass the first eight tests. The 2B, 4B, and 9B \methodname{} models detect 67.24\%, 79.65\%, and 81.25\% of these residual errors, respectively; the 9B recall matches the mean detection rate of eight uniformly sampled tests from each candidate's remaining suite.

For this residual comparison, the sampling frame is the remaining $M_c-8$ tests after the fixed eight-test prefix; the TACO calibration below uses the complete suite. Suppose that the complete test suite for candidate $c$ contains $M_c$ tests, of which $F_c$ expose its error. If $k$ tests are drawn uniformly without replacement, the probability of detecting the error is
\begin{align}
  p_c(k)
  =1-
  \frac{\binom{M_c-F_c}{\min\{k,M_c\}}}
       {\binom{M_c}{\min\{k,M_c\}}}.
  \label{eq:random-test-detection}
\end{align}
For TACO, the equivalent test count is the smallest integer $k$ at which mean candidate detection probability reaches model error recall; it is the independent full-suite calibration used in Figure~\ref{fig:test-verifier-frontier}(d). Candidate selection on LiveCodeBench fixes the candidates, test order, and scoring positions across all three scales and enumerates the tied sets at every finite test budget.

Figure~\ref{fig:test-verifier-frontier}(a) measures processing time under saturated batching on one NVIDIA A100 80GB GPU. The 4B model captures most of the gain from scale, while 9B obtains higher balanced accuracy at a modest additional latency. TACO provides an independent full-suite calibration of matched recall. Under ideal 64-process CPU parallelization, execution still takes longer than model judgment at the same recall.

The first few tests usually remove obvious errors, yet some correct and incorrect candidates retain the same number of passes. \methodname{} continues to rank these candidates, improving selection accuracy at every test budget for all three scales. As an incorrect program passes a larger fraction of its suite, more tests are needed to match the recall of \methodname{}.

\section{RQ3: Success prediction during editing}
\label{app:rq3-development}

\subsection{BigCodeBench complete functions and CollabLLM editing states}
\label{app:independent-trajectories}

BigCodeBench provides library-use tasks for complete-function evaluation, and CollabLLM trajectories on these tasks provide the editing states with execution outcomes~\citep{zhuo2025bigcodebench,wu2025collabllmpassiverespondersactive}. The former evaluate success prediction for finished code, while the latter evaluate whether the current state already satisfies the task. Comparison with base models on the same editing states separates the effect of model capacity from specialized training, with ROC AUC summarizing ranking quality.

CoderForge provides code states before and after real repository changes together with the project-test outcome of each patch~\citep{CoderForge2026}. Let $p_i$ denote candidate patch $i$, let $Y_i:=Y_{p_i}\in\{0,1\}$ be its project-test outcome, and let $\mathcal H_i$ be its set of modified units. The views $\boldsymbol z_{i,h}^{\mathrm{pre}}$ and $\boldsymbol z_{i,h}^{\mathrm{post}}$ are taken before and after modification $h$. The mean change in a candidate's label margin and the separation between successful and unsuccessful patches are
{\small
\begin{align*}
  \Delta_i
  &=\frac{1}{|\mathcal H_i|}\sum_{h\in\mathcal H_i}
    \left[m_{\boldsymbol\phi}^{\mathsf{repo},\mathsf{bin}}(\boldsymbol z_{i,h}^{\mathrm{post}})
    -m_{\boldsymbol\phi}^{\mathsf{repo},\mathsf{bin}}(\boldsymbol z_{i,h}^{\mathrm{pre}})\right],
  &
  D_{\mathrm{repo}}
  &=\mathbb E[\Delta_i\mid Y_i=1]-\mathbb E[\Delta_i\mid Y_i=0].
\end{align*}
}
A positive $D_{\mathrm{repo}}$ means that patches that eventually succeed receive a larger increase in PASS--FAIL label margin after editing. Table~\ref{tab:state-by-scale} reports BAcc on complete code and editing states, together with relative editing-state verdict-score AUC gains over the base models. Table~\ref{tab:state-transfer} separates candidate sources and reports CoderForge edit outcomes. The two tables distinguish current-state judgment from judgment of the direction of a change.

\section{RQ4: Candidate ranking and policy learning}
\label{app:rq4-decisions}

\subsection{Public data and comparison protocol}
\label{app:public-comparison-protocol}

All CodeJudge comparisons use binary success labels. Direct judgment and CodeJudge use Qwen3.5 at each matching scale, with CodeJudge following its published two-pass procedure. \methodname{} receives the same task and code, and no method executes tests at judgment time. The teacher uses the same prompt, output structure, and examples as \methodname{}. Figure~\ref{fig:binary-domain-breakdown} separates competitive-programming and repository results; Table~\ref{tab:binary-comparison-values} gives the exact values.

\begin{table}[!htbp]
  \caption{Binary verdict accuracy (\%) corresponding to Figure~\ref{fig:binary-domain-breakdown}. \cvmark{} marks \methodname{} rows; CodeRM-NT and Qwen3.5-397B-A17B are separate references rather than size-matched entries.}
  \label{tab:binary-comparison-values}
  \centering
  \small
  \setlength{\tabcolsep}{6pt}
  \begin{tabular}{llrrr}
    \toprule
    \cvhead
    Size & Method & Overall & Competition & Repository \\
    \midrule
    2B & Qwen3.5 & 64.60 & 61.67 & 70.29 \\
       & CodeJudge & 80.98 & 80.15 & 82.58 \\
    \cvidrow
       & \cvmark\methodname & 81.81 & 80.36 & 84.63 \\
    \midrule
    4B & Qwen3.5 & 75.96 & 81.84 & 64.55 \\
       & CodeJudge & 77.91 & 79.30 & 75.20 \\
    \cvidrow
       & \cvmark\methodname & 84.32 & 83.95 & 85.04 \\
    \midrule
    9B & Qwen3.5 & 81.18 & 84.37 & 75.00 \\
       & CodeJudge & 85.44 & 86.69 & 82.99 \\
    \cvidrow
       & \cvmark\methodname & 87.67 & 88.38 & 86.27 \\
    \midrule
    \cvband
    Ref. & CodeRM-NT & 67.04 & 58.71 & 83.20 \\
    \cvband
       & Teacher & 85.37 & 86.80 & 82.58 \\
    \bottomrule
  \end{tabular}
\end{table}

HumanEvalPack forms code pairs from a correct and an incorrect implementation of the same task, with both models receiving the same five judgments. Table~\ref{tab:humanevalpack-three-size} reports the complete pairwise results at all three scales.

\begin{table}[!htbp]
  \caption{RewardBench HumanEvalPack pairwise accuracy (\%) with matched pairs and budgets.}
  \label{tab:humanevalpack-three-size}
  \centering
  \small
  \setlength{\tabcolsep}{9.0pt}
  \begin{tabular}{lrrr}
    \toprule
    \cvhead
    Size & Base & \methodname & Delta \\
    \midrule
    2B & 67.53 & 70.68 & +3.15 \\
    4B & 68.75 & 72.97 & +4.22 \\
    \cvidrow
    \cvmark 9B & 73.48 & \textbf{78.15} & \textbf{+4.67} \\
    \bottomrule
  \end{tabular}
\end{table}

Table~\ref{tab:fixed-9b-controls} further examines the 9B model under changes in programming language, candidate source, and library-use requirements~\citep{lambert-etal-2025-rewardbench,doi:10.1126/science.abq1158,zhuo2025bigcodebench}. The main HumanEvalPack comparison computes pairwise accuracy within each correct--incorrect program pair. Language slices retain continuous judgment strength, so the table summarizes ranking quality with AUC over verdict log-odds. CodeContests and BigCodeBench produce discrete success verdicts and therefore report balanced accuracy. Each base-model and \methodname{} pair shares its prompt and scoring rule.

\begin{table}[!htbp]
  \caption{Matched 9B comparisons under changes in programming language, candidate source, and library-use tasks. Relative gains are computed against the Base from unrounded values; shading tracks the gain (darker is larger).}
  \label{tab:fixed-9b-controls}
  \centering
  \footnotesize
  \setlength{\tabcolsep}{5.6pt}
  \renewcommand{\arraystretch}{0.94}
  \begin{tabular}{@{}lllr r@{\hspace{9pt}}r@{}}
    \toprule
    \cvhead
    Shift & Dataset / subset & Metric & Base & \methodname & Rel. gain $\uparrow$ \\
    \midrule
    Language & HumanEvalPack Rust & AUC & .5980 & .6850 & \hgain{14.5} \\
     & HumanEvalPack JavaScript & AUC & .7400 & .7910 & \hgain{6.8} \\
     & HumanEvalPack Java & AUC & .7260 & .7570 & \hgain{4.3} \\
    \cmidrule(l){1-6}
    Candidate source & CodeContests human submissions & BAcc & .5237 & .5883 & \hgain{12.3} \\
     & CodeContests model submissions & BAcc & .7497 & .8668 & \hgain{15.6} \\
    \cmidrule(l){1-6}
    Library use & BigCodeBench complete functions & BAcc & .6811 & .7208 & \hgain{5.8} \\
    \bottomrule
  \end{tabular}
\end{table}

BigCodeBench tests within-problem selection, asking whether verdict scores rank a correct implementation first. Each pool contains correct and incorrect implementations of one task; ties receive the fraction of correct programs among the highest-scoring candidates. The main test set and independent complete-program evaluation measure overall success classification.

\begin{table}[!htbp]
  \caption{Within-problem selection on BigCodeBench complete functions (\%).}
  \label{tab:bigcodebench-complete-protocols}
  \centering
  \footnotesize
  \setlength{\tabcolsep}{5.2pt}
  \renewcommand{\arraystretch}{0.92}
  \begin{tabular}{lrrr}
    \toprule
    \cvhead
    Size & Base & \methodname & Delta \\
    \midrule
    2B & 55.56 & 61.11 & +5.56 \\
    4B & 54.76 & 59.13 & +4.37 \\
    \cvidrow
    \cvmark 9B & 57.54 & \textbf{63.89} & \textbf{+6.35} \\
    \bottomrule
  \end{tabular}
\end{table}

Within-problem Top-1 improves at all three scales, with the strongest result and largest gain at 9B (Table~\ref{tab:bigcodebench-complete-protocols}). The discrete verdicts therefore help select a correct implementation from alternatives for the same task.

\subsubsection{Selection objective}

For a complete candidate $c$, let $Y(c)\in\{0,1\}$ be its final correctness under a fixed complete test suite. The following analysis fixes a shared set of tasks and lets $K$ be the largest common test budget recorded for every candidate. Candidates for the same task share the test order $\boldsymbol h=(h_1,\ldots,h_K)$. The outcome of test $\ell$ is $x_\ell(c)\in\{0,1\}$, where $1$ denotes a pass. After the first $k$ tests, the number passed by a candidate is
\begin{align}
  e_k(c)=\sum_{\ell=1}^{k} x_\ell(c),
  \qquad 0\leq k\leq K.
  \label{eq:partial-execution}
\end{align}
For the candidate group $\mathcal C_i$ of task $i$, candidates with the most passes form the set
\begin{align}
  T_{i,k}=\underset{c\in\mathcal C_i}{\argmax}\ e_k(c).
  \label{eq:top-test-stratum}
\end{align}
Given a ranking function $f$, define the candidate selected from $T_{i,k}$ and its mean correctness as
\begin{align}
  \widehat c_{i,k}(f)
  &\sim\operatorname{Unif}\!\left(
    \underset{c\in T_{i,k}}{\argmax}\ f(c)
  \right),
  &
  V_k(f)
  &=\mathbb{E}_i\!\left[Y\bigl(\widehat c_{i,k}(f)\bigr)\right].
  \label{eq:evidence-constrained-objective}
\end{align}
For \methodname{}, $f(c)=\widehat s_{\boldsymbol\phi}^{\mathrm{gen},\mathsf{sol},\mathsf{bin},5}(\boldsymbol z(c))$. We first compare observed test results and then use mean utility over five binary judgments to distinguish candidates with the same number of passes.
\begin{align}
  c\succ_{\textit{hyb}}c'
  \quad\Longleftrightarrow\quad
  \bigl(e_k(c),f(c)\bigr)
  >_{\textit{lex}}
  \bigl(e_k(c'),f(c')\bigr).
  \label{eq:lexicographic}
\end{align}
Let $\widetilde c_{i,k}$ be a candidate chosen uniformly from $T_{i,k}$, let $H_{i,k}$ indicate whether that set contains both correct and incorrect programs, and let $\Delta_{i,k}(f)$ be the gain of within-set ranking over uniform selection. Then
\begin{align}
  \widetilde c_{i,k}
  &\sim\operatorname{Unif}(T_{i,k}),\nonumber\\
  H_{i,k}
  &=\mathbf 1\!\left[\exists c,c'\in T_{i,k},\ Y(c)\ne Y(c')\right],\nonumber\\
  \Delta_{i,k}(f)
  &=\mathbb{E}\!\left[
    Y\bigl(\widehat c_{i,k}(f)\bigr)
    -Y(\widetilde c_{i,k})
  \right],\nonumber\\
  V_k(f)-V_k^{\textit{unif}}
  &=\mathbb{E}_i\!\left[H_{i,k}\Delta_{i,k}(f)\right],
  \qquad
  V_k^{\textit{unif}}=\mathbb{E}_i[Y(\widetilde c_{i,k})].
  \label{eq:tie-decomposition}
\end{align}
Equation~\eqref{eq:tie-decomposition} decomposes selection gain into the prevalence of mixed-correctness ties after limited testing and the ranking function's accuracy within them.

To express selection gains as a test budget, define for ranking function $f$ after $k$ executed tests
\begin{align}
  k_{\textit{sel}}^\star(k,f)
  =\min\bigl\{k'\in\{0,\ldots,K\}\mid V_{k'}^{\textit{unif}}\ge V_k(f)\bigr\},
  \qquad \min\varnothing:=+\infty.
  \label{eq:selection-equivalent-tests}
\end{align}
$k_{\textit{sel}}^\star(k,f)$ is the fewest tests needed to reach $V_k(f)$ from test outcomes alone, without a verifier. For finite $k_{\textit{sel}}^\star(k,f)\ge k\ge1$, the relative reduction in test calls is $1-k/k_{\textit{sel}}^\star(k,f)$.

\subsubsection{Complete candidate-selection results}

\begin{figure*}[t]
  \centering
  \includegraphics[width=0.92\textwidth]{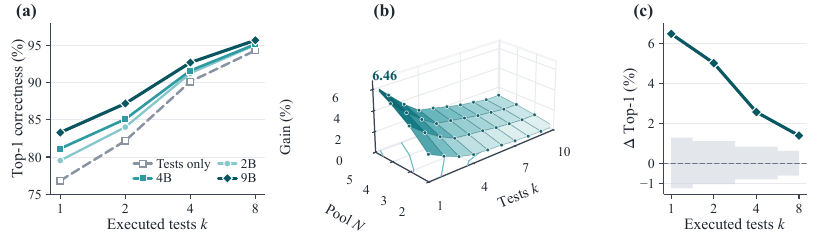}
  \caption{Candidate selection after limited testing on the fixed five-candidate support. (a) Top-1 using tests or \methodname{} at three scales. (b) 9B gain over pool size $N$ and test count $k$. (c) Observed and within-group-permuted gain intervals.}
  \label{fig:three-size-candidate-frontier}
\end{figure*}

Expanding a candidate pool from two to five programs creates more groups that tie on observed tests but differ in final correctness. On the fixed five-candidate support, \methodname{} improves selection across scales, pool sizes, and test counts; permuting scores within each group removes the gain (Table~\ref{tab:full-frontier}; Figure~\ref{fig:three-size-candidate-frontier}). Panel (a) of Table~\ref{tab:full-frontier} uses the natural candidate support (933 groups and 4,492 candidates), whereas panels (b,c) and both frontier figures use a fixed five-candidate support (760 groups, 3,800 candidates, and 456 tasks) with exact subset enumeration.

\begin{table*}[t]
  \caption{Candidate selection with limited tests. (a) 9B equivalent-test operating points on the natural candidate support; (b) pool size and ties; (c) gains across scales on the fixed five-candidate support. Gains in (b,c) are absolute differences (percentage points) from uniform selection among execution-tied candidates; errors are task-bootstrap SDs.}
  \label{tab:full-frontier}
  \centering
  \footnotesize
  \renewcommand{\arraystretch}{0.94}
  \begin{minipage}[t]{.57\textwidth}
    \centering
    \textit{(a) 9B natural-support equivalent test budget}\par\vspace{0.5mm}
    \setlength{\tabcolsep}{3.4pt}
    \begin{tabular}{rrrrr}
      \toprule
      \cvhead
      $k$ & + \methodname & $k_{\textit{sel}}^\star$ & Tests only & Fewer test calls\\
      \midrule
      1 & 80.71\% & 3  & 85.02\% & 66.7\%\\
      2 & 84.42\% & 3  & 85.02\% & 33.3\%\\
      4 & 90.45\% & 6  & 91.35\% & 33.3\%\\
      8 & 94.25\% & 10 & 94.64\% & 20.0\%\\
      \bottomrule
    \end{tabular}
  \end{minipage}\hfill
  \begin{minipage}[t]{.39\textwidth}
    \centering
    \textit{(c) Fixed five-candidate groups: absolute gain (pp)}\par\vspace{0.5mm}
    \setlength{\tabcolsep}{4.5pt}
    \begin{tabular}{lrrrr}
      \toprule
      \cvhead
      Size & $k=1$ & $k=2$ & $k=4$ & $k=8$ \\
      \midrule
      2B & +2.70 & +1.83 & +1.12 & +.74 \\
      4B & +4.30 & +2.90 & +1.47 & +.84 \\
      \cvidrow
      \cvmark 9B & \textbf{+6.46} & \textbf{+5.00} & \textbf{+2.55} & \textbf{+1.38} \\
      \bottomrule
    \end{tabular}
  \end{minipage}

  \vspace{2.0mm}
  \begin{minipage}[t]{.76\textwidth}
    \centering
    \textit{(b) Fixed-support candidate-pool size and absolute gain (pp)}\par\vspace{0.5mm}
    \begin{tabular}{rrrrr}
      \toprule
      \cvhead
      $k$ & Mixed-label ties $2\!\to\!5$ & 2 candidates & 5 candidates & Difference\\
      \midrule
      1 & 17.79\% $\to$ 46.18\% & +2.57 & +6.46 & $+3.89\pm.58$\\
      2 & 12.97\% $\to$ 35.26\% & +1.82 & +5.00 & $+3.18\pm.51$\\
      4 & 7.03\% $\to$ 20.53\% & +.84 & +2.55 & $+1.72\pm.35$\\
      8 & 4.12\% $\to$ 11.84\% & +.43 & +1.38 & $+.95\pm.28$\\
      \bottomrule
    \end{tabular}
  \end{minipage}
\end{table*}

\begin{figure*}[t]
  \centering
  \includegraphics[width=0.86\textwidth]{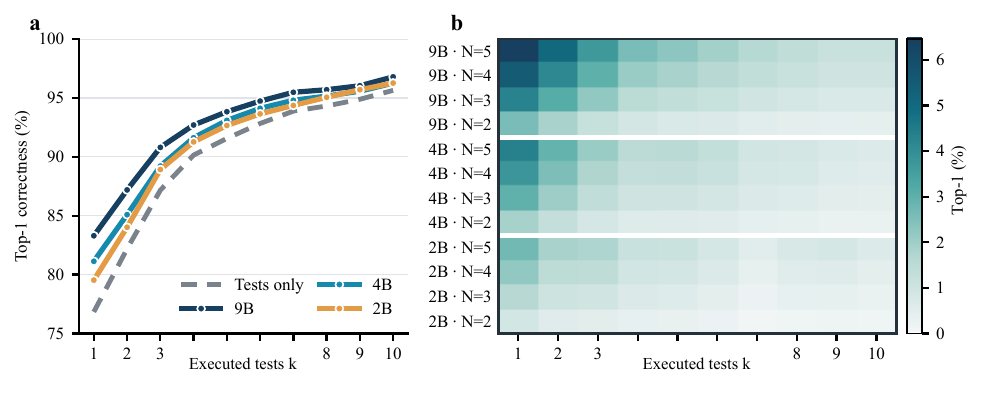}
  \caption{Candidate-selection frontier across scales on the fixed five-candidate support. (a) Top-1 using tests or \methodname{} judgments. (b) Gain by pool size $N$ and test count $k$.}
  \label{fig:three-size-candidate-frontier-full}
\end{figure*}

Figure~\ref{fig:three-size-candidate-frontier-full} shows the three-scale frontier over every test position and candidate-pool size.

\subsection{Policy learning}
\label{app:reward-to-policy}

The three competitive-programming training arms start from the same Qwen3.5-4B policy and use GRPO on the same tasks and update window. They use the mean pass rate over five tests, the released CodeRM-NT scalar, or one binary judgment from 4B \methodname{}. For a policy-generated candidate $c$, let $x_\ell(c)\in\{0,1\}$ indicate whether test $\ell$ passes, let $\boldsymbol y(c)$ be the response from \methodname{}, and let $R_{\mathrm{NT}}(c)$ be the released CodeRM-NT score on the terminal code. The three rewards are
\begin{align*}
  r_{\textit{test}}(c)
  &=\frac{1}{5}\sum_{\ell=1}^{5}x_\ell(c),
  &
  r_{\mathrm{NT}}(c)
  &=R_{\mathrm{NT}}(c),
  &
  r_{\mathrm{CV}}(c)
  &=\mathbf 1[\Verdict(\boldsymbol y(c))=\mathrm{AC}].
\end{align*}
Each arm is evaluated for accuracy on OpenR1 and LiveCodeBench v6 after the same update window for three paired random seeds.

Project-repair training uses the same Qwen3.5-4B policy, full-parameter GRPO on BugsInPy tasks, repositories separate from final evaluation, and three paired random seeds. The reward models are Qwen3.5-9B, the released Rishubi/CodeRM-NT model, and 9B \methodname{}. Qwen and \methodname{} provide normalized PASS probabilities; CodeRM-NT contributes its released raw scalar. Let $\mathcal Z(c)$ be the code views associated with a candidate patch and $\sigma$ the logistic function. For $R\in\{\mathrm{Qwen},\mathrm{CV}\}$, the normalized PASS-label score $a_R$ and repository reward are
\begin{align*}
  a_R(\boldsymbol z)
  &=s_R^{\mathrm{lab},\mathsf{repo},\mathsf{bin}}(\boldsymbol z)
    =\sigma\!\left(m_R^{\mathsf{repo},\mathsf{bin}}(\boldsymbol z)\right),
  &
  r_R(c)
  &=\frac{1}{|\mathcal Z(c)|}
    \sum_{\boldsymbol z\in\mathcal Z(c)}a_R(\boldsymbol z),
\end{align*}
where $m_R^{\mathsf{repo},\mathsf{bin}}$ is given by Equation~\eqref{eq:verdict-margin}. For CodeRM-NT, $r_{\mathrm{NT}}(c)=R_{\mathrm{NT}}(c)$ uses the released scalar on the terminal code under the same task interface. Final patch pass rate is evaluated on SWE-bench Verified~\citep{jimenez2024swebench}.

\begin{table}[!htbp]
  \caption{Final task success after training with different rewards (\%). The Test/Qwen column is the execution-reward arm for competitive programming and the Qwen-reward arm for repository repair. Mean $\pm$ one sample SD is computed across three paired seeds.}
  \label{tab:reward-to-policy}
  \centering
  \scriptsize
  \setlength{\tabcolsep}{3.4pt}
  \renewcommand{\arraystretch}{.82}
  \begin{tabular}{llrrr}
    \toprule
    \cvhead
    Evaluation & Seed & Test/Qwen & CodeRM-NT & \methodname{} \\
    \midrule
    OpenR1 & S42 & 20.76 & 19.07 & \textbf{22.46} \\
           & S43 & 21.61 & 22.03 & \textbf{23.73} \\
           & S44 & 20.34 & 20.34 & \textbf{21.61} \\
    \cvband
           & \textbf{Mean} & $20.90\pm0.65$ & $20.48\pm1.49$ & $\mathbf{22.60\pm1.07}$ \\
    \midrule
    LiveCodeBench v6 & S42 & 28.57 & 29.14 & \textbf{29.71} \\
           & S43 & 29.14 & 29.71 & \textbf{30.86} \\
           & S44 & 27.43 & 28.00 & \textbf{29.14} \\
    \cvband
           & \textbf{Mean} & $28.38\pm0.87$ & $28.95\pm0.87$ & $\mathbf{29.90\pm0.87}$ \\
    \midrule
    SWE-bench Verified & S42 & 20.2 & 20.8 & \textbf{22.6} \\
           & S43 & 22.2 & 21.4 & \textbf{22.8} \\
           & S44 & 19.8 & 19.6 & \textbf{20.8} \\
    \cvband
           & \textbf{Mean} & $20.7\pm1.3$ & $20.6\pm0.9$ & $\mathbf{22.1\pm1.1}$ \\
    \bottomrule
  \end{tabular}
\end{table}

Table~\ref{tab:reward-to-policy} contains six independently trained seed pairs, three for competitive programming and three for repository repair. In every pair, the \methodname{}-rewarded policy exceeds its Test/Qwen counterpart on every evaluated benchmark (exact two-sided sign test over training pairs, $p=0.031$). Per seed, it solves 3--5 more of the 236 OpenR1 tasks, 2--3 more of the 175 LiveCodeBench v6 tasks, and 3--12 more of the 500 SWE-bench Verified instances.

\begin{figure*}[t]
  \centering
  \includegraphics[width=0.90\textwidth]{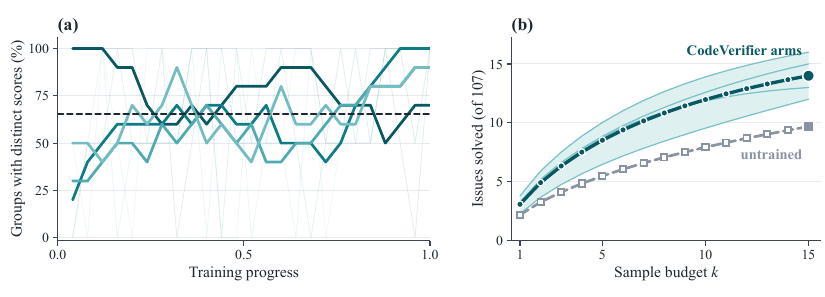}
  \caption{Repository-repair reward resolution and policy gains. (a) Fraction of same-task groups receiving nonconstant \methodname{} scores across four independent runs; faint curves show recorded steps, solid curves show five-step moving means, and the horizontal dashed line shows the aggregate mean. (b) Expected solved tasks out of 107 from the pass@k estimator; thin curves are the four trained runs, the dark curve is their mean, and shading shows their run-wise min--max range.}
  \label{fig:repo-reward-capability}
\end{figure*}

An independent repository-repair study further examines score resolution among patches for the same task and the value of multiple samples. This diagnostic is separate from the normalized PASS-label policy comparison above. In all four runs, \methodname{} assigns distinct scores to most same-task patch groups, and the resulting policies solve more tasks at every sampling budget (Figure~\ref{fig:repo-reward-capability}).

With five samples on the 107-task collection, the four trained policies solve $8.52\pm1.49$ tasks in expectation, compared with $5.49$ for the untrained policy. The standard deviation is computed across the four trained runs.

\FloatBarrier
\section{Additional Controls and Comparisons}
\label{app:review-controls}

These analyses reuse the main evaluation protocols and provide matched controls for attribution, seed stability, and direct reward-model comparison.

\subsection{Matched training control and seed stability}
\label{app:matched-control}

This control holds the labeled data fixed and varies only the supervised output. Both arms start from the evidence-projected SFT checkpoint (Table~\ref{tab:three-size}), use the same 1,941 online records in the same order, the same 60-update budget, and the same held-out 1,435-state test set. The verdict-only arm is rewarded on the verdict alone; the joint arm receives the verdict-and-region utility as one response-level advantage, as in the ``Shared adv.'' configuration. Absolute values therefore remain near the projected-SFT row, and the comparison isolates the effect of region supervision. Line recall and coverage hit are localization readouts, and joint F1 is the combined verdict--IoU readout of the frozen evaluator.

\begin{table}[!htbp]
  \caption{Three-seed matched control on the fixed 1,435-state test set. Values are mean $\pm$ sample SD; the last column is joint minus verdict-only.}
  \label{tab:matched-control}
  \centering
  \scriptsize
  \setlength{\tabcolsep}{3.2pt}
  \begin{tabular*}{\linewidth}{@{\extracolsep{\fill}}lrrr@{}}
    \toprule
    \cvhead
    Metric & Verdict-only & Joint & $\Delta$ (pp) \\
    \midrule
    Verdict accuracy (\%) & $78.82\pm.37$ & $78.84\pm.15$ & $+0.02\pm.26$ \\
    Line recall (\%) & $53.52\pm.38$ & $54.19\pm.25$ & $+0.67\pm.18$ \\
    Coverage (\%) & $77.10\pm.47$ & $77.82\pm.50$ & $+0.72\pm.08$ \\
    Joint F1 & $.5419\pm.0029$ & $.5458\pm.0033$ & $+.0038\pm.0031$ \\
    \bottomrule
  \end{tabular*}
\end{table}

The verdict field remains stable across the matched seeds, while region recall, coverage, and joint F1 improve in every seed (Table~\ref{tab:matched-control}).

To further separate structured supervision from training scale on the same 9B backbone, splits, decoding protocol, and frozen 1,435-state test pool, we trained a verdict-only SFT baseline that retains only the binary verdict target. Verdict-only SFT achieves 1,098/1,435 = 76.52\% binary accuracy, compared with 87.67\% for full \methodname{}.

To verify that the Stage-II routing gain in Table~\ref{tab:three-size} exceeds training-seed variance, Table~\ref{tab:routing-seed-control} evaluates three independent 100-update seeds of Full \rvpg{} against Shared, routed on the frozen 1,435-state test set. Full \rvpg{} improves over Shared, routed in every seed, raising mean $G$ from $0.530$ to $0.603$. On a fixed 9B checkpoint, a gradient-direction audit directly measures the scalar-cancellation mechanism in Proposition~\ref{prop:scalar-cancellation}: merging verdict and region feedback into a shared scalar yields a region-token gradient cosine of $0.431$, reduces the gradient-norm ratio to $0.684$, reverses or zeroes $34.7\%$ of region advantages after merging, and leaves $35.2\%$ of region advantages opposite in sign to the merged scalar advantage.

\begin{table}[!htbp]
  \caption{Three-seed 100-update routing comparison on the frozen 1,435-state test set. Full \rvpg{} consistently exceeds Shared, routed across all three seeds, raising mean $G$ from $0.530$ to $0.603$.}
  \label{tab:routing-seed-control}
  \centering
  \footnotesize
  \setlength{\tabcolsep}{6pt}
  \begin{tabular}{llrrr}
    \toprule
    \cvhead
    Seed & Arm & Verdict Acc. & Correct / 1,435 & $G$ \\
    \midrule
    43 & Full \rvpg{} & 0.785 & 1,126 & \textbf{0.597} \\
    43 & Shared, routed & 0.782 & 1,123 & 0.526 \\
    \midrule
    44 & Full \rvpg{} & 0.794 & 1,140 & \textbf{0.608} \\
    44 & Shared, routed & 0.789 & 1,132 & 0.534 \\
    \midrule
    45 & Full \rvpg{} & 0.788 & 1,131 & \textbf{0.604} \\
    45 & Shared, routed & 0.786 & 1,127 & 0.531 \\
    \midrule
    \cvband
    Mean & Full \rvpg{} vs.\ Shared, routed & 0.789 vs.\ 0.786 & 1,132.3 vs.\ 1,127.3 & \textbf{0.603} vs.\ 0.530 \\
    \bottomrule
  \end{tabular}
\end{table}

\subsection{Direct reward-model comparison protocol}
\label{app:direct-rm}

Table~\ref{tab:direct-rm-main} in the main text evaluates external code reward models on the same 1,435-state chronologically held-out test set used in Table~\ref{tab:three-size}, reporting balanced accuracy (the arithmetic mean of successful-class and failed-class recall). CodeScaler-1.7B, CodeScaler-8B~\citep{zhu2026codescalerscalingcodellm}, and AceCodeRM-7B~\citep{zeng-etal-2025-acecoder} are scored with their released checkpoints under the identical input pool and evaluation metric; \methodname{}-9B reaches $84.87\%$ balanced accuracy, exceeding AceCodeRM-7B ($72.46\%$) by $12.41$ percentage points, CodeScaler-8B ($72.03\%$) by $12.84$ percentage points, and CodeScaler-1.7B ($65.77\%$) by $19.10$ percentage points.

\section{Gradients of Field-wise Routing}
\label{app:routing-proof}

Let $h_{i,j,t}=\log\pi_{\boldsymbol\theta}(y_{i,j,t}\mid\boldsymbol z_i,\boldsymbol y_{i,j,<t})$, let $h^{\mathrm{ref}}_{i,j,t}=\log\pi_{\mathrm{ref}}(y_{i,j,t}\mid\boldsymbol z_i,\boldsymbol y_{i,j,<t})$, and write $d_{i,j,t}=h^{\mathrm{ref}}_{i,j,t}-h_{i,j,t}$. The ratio $\widetilde\rho_{i,j,t}$ in Equation~\eqref{eq:main-ratios} satisfies
$\widetilde\rho_{i,j,t}=\rho_{i,j}$. When differentiating, we treat sampled responses, non-padding indicators, field advantages, the old policy, and the reference policy as constants. Assume $0<\epsilon_-<1$ and $\epsilon_+>0$, and define the unclipped indicator
\begin{align}
  c^{\mathrm{clip}}_{i,j,t}
  =
  \begin{cases}
    1, & A^{\mathrm{tok}}_{i,j,t}>0
         \text{ and }\rho_{i,j}<1+\epsilon_+,\\
    1, & A^{\mathrm{tok}}_{i,j,t}<0
         \text{ and }\rho_{i,j}>1-\epsilon_-,\\
    0, & \text{otherwise}.
  \end{cases}
  \label{eq:clip-indicator}
\end{align}

Let $\mathcal L_{i,j}$ denote the $n_{i,j}^{-1}\sum_t$ term for response $(i,j)$ in Equation~\eqref{eq:rvpg-objective}. Then
\begin{align*}
  \mathcal L_{\mathrm{RVPG}}
  =\frac{1}{|\mathfrak B|}
   \sum_{(i,j)\in\mathfrak B}\mathcal L_{i,j}.
\end{align*}

\begin{proposition}[Field-position gradient of the response-level surrogate]
\label{prop:routing-gradient}
Away from clipping boundary points, the gradient contributed by response $(i,j)$ at position $s$ in Equation~\eqref{eq:rvpg-objective} is
\begin{align}
  \frac{\partial\mathcal L_{i,j}}
       {\partial h_{i,j,s}}
  =\frac{w_{i,j,s}}{n_{i,j}}
   \left[
     -\rho_{i,j}c^{\mathrm{clip}}_{i,j,s}A^{\mathrm{tok}}_{i,j,s}
     +\beta\bigl(1-e^{d_{i,j,s}}\bigr)
   \right].
  \label{eq:full-local-gradient}
\end{align}
The task term at position $s$ is determined by $A^{\mathrm{tok}}_{i,j,s}$, while all positions share the clipping scale $\rho_{i,j}$. At the upper boundary for a positive advantage or the lower boundary for a negative advantage, $c^{\mathrm{clip}}_{i,j,s}$ may be replaced by the corresponding subgradient coefficient in $[0,1]$.
\end{proposition}

\begin{proof}
The stop-gradient operator treats $\operatorname{sg}[\rho_{i,j}]$ and $\operatorname{sg}[h_{i,j,t}]$ as constants. Therefore,
\begin{align*}
  \frac{\partial\widetilde\rho_{i,j,t}}
       {\partial h_{i,j,s}}
  =\rho_{i,j}\mathbf 1[s=t].
\end{align*}
For a positive advantage, the clipped task term retains its gradient only when $\rho_{i,j}<1+\epsilon_+$. For a negative advantage, it retains its gradient only when $\rho_{i,j}>1-\epsilon_-$. These are precisely the two cases in Equation~\eqref{eq:clip-indicator}. Moreover, because $d_{i,j,t}=h^{\mathrm{ref}}_{i,j,t}-h_{i,j,t}$,
\begin{align*}
  \frac{\partial}{\partial h_{i,j,s}}
  \bigl(e^{d_{i,j,t}}-d_{i,j,t}-1\bigr)
  =\bigl(1-e^{d_{i,j,t}}\bigr)\mathbf 1[s=t].
\end{align*}
Substituting both parts into the single-response term of Equation~\eqref{eq:rvpg-objective} yields Equation~\eqref{eq:full-local-gradient}.
\end{proof}

\begin{corollary}[Field-wise direction preservation under response-level clipping]
\label{cor:fieldwise-alignment}
For any $(i,j)\in\mathfrak B$ and any verdict or region position $s$ satisfying $w_{i,j,s}=1$, suppose that the task term at that position is unclipped and $A^{\mathrm{tok}}_{i,j,s}\ne0$. If
\begin{align*}
  \rho_{i,j}|A^{\mathrm{tok}}_{i,j,s}|
  >\beta|1-e^{d_{i,j,s}}|,
\end{align*}
then the negative partial derivative of the batch objective with respect to that log-probability coordinate satisfies
\begin{align}
  \operatorname{sign}\!\left(
    -\frac{\partial\mathcal L_{\mathrm{RVPG}}}
           {\partial h_{i,j,s}}
  \right)
  =\operatorname{sign}(A^{\mathrm{tok}}_{i,j,s})
  =
  \begin{cases}
    \operatorname{sign}(s^{\mathrm v}_{i,j}-\bar s_i^{\mathrm v}),
      & s\in\mathcal T^{\mathrm v}_{i,j},\\
    \operatorname{sign}(s^{\mathrm B}_{i,j,a}-\mu_i^{\mathrm B}),
      & s\in\mathcal T^{\mathrm B}_{i,j,a}.
  \end{cases}
  \label{eq:fieldwise-alignment}
\end{align}
\end{corollary}

\begin{proof}[Proof of Corollary~\ref{cor:fieldwise-alignment}]
An unclipped valid position satisfies $w_{i,j,s}=c^{\mathrm{clip}}_{i,j,s}=1$. After negating Equation~\eqref{eq:full-local-gradient}, the strict inequality in the corollary ensures that the magnitude of the task term exceeds that of the reference term. The sign of the negative partial derivative is therefore determined by $A^{\mathrm{tok}}_{i,j,s}$. For $(i,j)\in\mathfrak B$,
\begin{align*}
  \frac{\partial\mathcal L_{\mathrm{RVPG}}}
       {\partial h_{i,j,s}}
  =\frac{1}{|\mathfrak B|}
   \frac{\partial\mathcal L_{i,j}}
        {\partial h_{i,j,s}}.
\end{align*}
Because $|\mathfrak B|^{-1}>0$, batch averaging does not change this sign. Equation~\eqref{eq:token-routing} and $\alpha_v,\alpha_B>0$ then yield the two branches of Equation~\eqref{eq:fieldwise-alignment} for verdict and region positions.
\end{proof}

Equation~\eqref{eq:full-local-gradient} assigns the global advantage to verdict coordinates and each local advantage to its region coordinates; the remaining positions are regularized by KL. The shared model parameters accumulate these contributions through the chain rule:
\begin{align*}
  \nabla_{\boldsymbol\theta}\mathcal L_{i,j}
  =\sum_s
  \frac{\partial\mathcal L_{i,j}}{\partial h_{i,j,s}}
  \nabla_{\boldsymbol\theta}h_{i,j,s}.
\end{align*}

In Table~\ref{tab:shared-routing-control}, full \rvpg{} and Shared, routed update the same verdict and region fields, but differ in whether those fields receive field-specific or shared advantages. Shared adv. additionally assigns the shared advantage across the complete response.

\section{Additional Discussion of Related Work}
\label{app:related-work}

Our approach derives supervision from dynamic execution and successful repairs, then uses the trained verifier for code ranking, policy rewards, and repository-level agents.

\subsection{Dynamic verification, test adequacy, and program synthesis}
\label{app:related-dynamic}

Dynamic software verification has long relied on finite execution to approximate program semantics. Mutation testing measures whether a test suite exposes errors through controlled program changes, while work on test oracles distinguishes input coverage from correctness determination~\citep{DBLP:journals/computer/DeMilloLS78,6963470}. DART and KLEE expand execution coverage with path constraints; Randoop and EvoSuite generate tests through feedback and search, respectively; and fuzzing extends the same idea to large-scale defect discovery~\citep{DBLP:conf/pldi/GodefroidKS05,DBLP:conf/osdi/CadarDE08,DBLP:conf/icse/PachecoLEB07,DBLP:conf/sigsoft/FraserA11,8863940}. Finding such counterexamples requires path exploration, environment construction, or repeated execution.

Program synthesis casts code generation as search for a program satisfying a specification, while research on software naturalness provides an empirical basis for learning program properties from code distributions~\citep{DBLP:journals/ftpl/GulwaniPS17,DBLP:conf/icse/HindleBSGD12}. When finite tests approximate the specification, passing them does not necessarily imply program correctness. Empirical studies of online-judge tests and patch audits in automated repair have both observed this gap~\citep{DBLP:conf/issta/LiuHZCSHH023,DBLP:conf/issta/QiLAR15}. \methodname{} learns verdicts from execution outcomes and regions from subsequent successful repairs.

\subsection{Code-generation benchmarks and test generation}
\label{app:related-benchmarks}

Early evaluation of code language models focused on generating complete programs from problem statements. HumanEval, APPS, and AlphaCode cover function completion, programming problems, and competitive candidate search, while studies of program synthesis with language models systematically examine how prompting and sampling affect problem-solving ability~\citep{DBLP:journals/corr/abs-2107-03374,NEURIPS_DATASETS_AND_BENCHMARKS2021_c24cd76e,doi:10.1126/science.abq1158,DBLP:journals/corr/abs-2108-07732}. Later benchmarks broaden both program types and evaluation targets. DS-1000 covers data-science code; TACO and LiveCodeBench cover a wider range of algorithmic problems; BigCodeBench emphasizes complex function calls; and CRUXEval evaluates execution reasoning~\citep{pmlr-v202-lai23b,li2023tacotopicsalgorithmiccode,jain2025livecodebench,zhuo2025bigcodebench,pmlr-v235-gu24c}. SciCode extends evaluation to scientific programming, while UOJ-Bench places generation, attack, and repair of competitive code in one task framework~\citep{NEURIPS2024_36850592,DBLP:journals/corr/abs-2606-12864}.

The credibility of a benchmark score depends on whether its tests cover the task requirements. Re-executing generated code against stronger tests shows that original pass rates can overestimate correctness~\citep{NEURIPS2023_43e9d647}. SciCode-Verified identifies a complementary problem: defective specifications and grading can reject correct scientific code and underestimate model ability~\citep{hu2026scicodeverifiedbenchmarkdefectsunderestimated}. TestEval and TestGenEval approach the issue from the other side by directly measuring a model's ability to generate realistic tests~\citep{wang-etal-2025-testeval,DBLP:conf/iclr/JainSR25}. Recent analyses of code verification further show that generation, testing, and verification capabilities do not improve in lockstep~\citep{NEURIPS2025_c8ec1867,zhang2025codingtriangledoeslarge}. \methodname{} places verdicts, repair-region alignment, and ranking after limited testing in one model.

\subsection{Outcome verifiers, process rewards, and model judges}
\label{app:related-verifiers}

Learned verifiers first demonstrated the complementarity of sampling and selection in mathematical reasoning. Outcome verifiers learn whether a final answer is correct, while process supervision assigns feedback to intermediate reasoning steps~\citep{cobbe2021trainingverifierssolvemath,uesato2022solvingmathwordproblems,DBLP:conf/iclr/LightmanKBEBLLS24}. Generative verifiers cast judgment as autoregressive generation, allowing a model to produce both a conclusion and its basis~\citep{DBLP:conf/iclr/ZhangHBKKA25}.

Learned code verification has expanded from final candidates to execution behavior and the generation process. LEVER learns candidate correctness from execution outcomes, Fault-Aware CodeRanker predicts failure risk, and CodeJudge directly judges program semantics~\citep{pmlr-v202-ni23b,NEURIPS2022_5762c579,tong-zhang-2024-codejudge}. SWE-IF further aligns code evaluation with human preferences, while the CompassVerifier and CompassJudger series support multiple judgment formats and verifiable rewards~\citep{zhong2026sweifaligningcodeevaluation,liu-etal-2025-compassverifier,cao2024compassjudger1allinonejudgemodel,zhang2025compassjudger2generalistjudgemodel}. CodePRM and process-supervised reinforcement learning distribute execution feedback over generation, whereas dynamic test scheduling and CURE jointly consider testing resources and test models~\citep{li-etal-2025-codeprm,ye-etal-2025-process,ma-etal-2025-dynamic,NEURIPS2025_d38653cd}.

Repository tasks extend code rewards from a single answer to a complete trajectory. SWE-RM learns repository rewards without online execution, process rewards detect trajectory deviations and guide later behavior, and CodeRM-NT and CodeScaler use learned code scores for training or inference-time selection~\citep{shum2026swerm,gandhi2025agentsastraycoursecorrectingswe,xia-etal-2026-coderm,zhu2026codescalerscalingcodellm}. ExecVerify explicitly constructs executable step-wise rewards, while Aletheia studies training when the verifier and policy change together. AgentV-RL and Agentic Verifier further allow a verifier to search actively for evidence~\citep{tang-etal-2026-execverify,venkatkrishna2026aletheiamakesrlvrcode,zhang-etal-2026-agentv,DBLP:journals/corr/abs-2602-04254}. Verification Horizon systematically analyzes how the rewards available to a policy change across stages~\citep{wang2026verificationhorizonsilverbullet}.

A parallel line of work studies model judges. MT-Bench uses language models for open-ended comparison, while RewardBench and RM-Bench use difficult preference pairs to test whether reward models can ignore superficial style~\citep{NEURIPS2023_91f18a12,lambert-etal-2025-rewardbench,ICLR2025_6da1eec8}. Code-preference data can be constructed through synthetic evolution or model judging, and CodeUltraFeedback extends this supervision to code alignment~\citep{liu2024learningcodepreferencesynthetic,10.1145/3736407}. LLM-as-a-Verifier further studies general-purpose verifiers for selection, progress estimation, and policy optimization~\citep{kwok2026llmasaverifiergeneralpurposeverificationframework}. \methodname{} determines success from execution outcomes and constrains relevant regions with subsequent successful repairs.

\subsection{Search and reinforcement learning from execution feedback}
\label{app:related-rl}

Code tasks can turn execution outcomes directly into policy rewards. CodeRL and RLTF establish methods for training code models with test feedback, and RLEF applies execution feedback to stronger code policies~\citep{NEURIPS2022_8636419d,DBLP:journals/tmlr/LiuZXF00Y23,pmlr-v267-gehring25a}. At inference, CodeT reranks candidates with generated tests, while self-debugging, Reflexion, and LDB revise programs using language feedback or runtime states~\citep{chen2023codet,ICLR2024_2460396f,NEURIPS2023_1b44b878,zhong-etal-2024-debug}. These methods condition search on code state.

Automated test synthesis and search provide additional routes to rewards. AceCoder supports reinforcement learning with generated tests, Thinking Before Running and Reason-Code integrate execution feedback into candidate exploration, and step-level rewards can train multi-turn code generation~\citep{zeng-etal-2025-acecoder,zhang-etal-2025-thinking,li-peng-2026-reason,pmlr-v267-jain25a}. rStar-Coder, CodeRL+, and ReflexiCoder improve code policies through large-scale verification data, execution-semantic alignment, and self-reflection, respectively~\citep{NEURIPS2025_54e847e1,jiang-etal-2026-coderl,jiang-etal-2026-reflexicoder}. Reasoning Through Execution combines process and outcome rewards within one training procedure~\citep{pmlr-v267-yu25f}.

RLVR places this direction within a broader framework for verifiable reasoning. PPO provides a basis for stable policy updates, GRPO in DeepSeekMath reduces the cost of value estimation for group-wise policy optimization, and DeepSeek-R1 demonstrates how verifiable rewards shape reasoning behavior~\citep{schulman2017proximalpolicyoptimizationalgorithms,shao2024deepseekmathpushinglimitsmathematical,D14nature}. Later analysis shows that the outcome of R1-Zero-style training depends jointly on the initial model, reward, and optimization process~\citep{liu2025understandingr1zeroliketrainingcritical}. The online stage of \methodname{} optimizes verdict and region generation, after which our policy experiments use the trained verdict as a reward.

\subsection{Repository-level coding agents and long-horizon trajectories}
\label{app:related-agents}

Early repository-level code research focused on using cross-file context to complete code. RepoCoder generates completions through iterative retrieval, and RepoBench systematically measures the use of repository context~\citep{zhang-etal-2023-repocoder,liu2024repobench}. SWE-bench later defined software repair using real issues and repository tests. SWE-agent, AutoCodeRover, and OpenHands advance automated software development through agent interfaces, repository search, and a general tool platform, respectively~\citep{jimenez2024swebench,NEURIPS2024_5a7c9475,10.1145/3650212.3680384,ICLR2025_a4b6ad6b}. SWE-Lancer and SWE-Bench Pro extend evaluation to real assignments and long-horizon tasks, while Multi-SWE-bench covers several programming languages~\citep{pmlr-v267-miserendino25a,DBLP:journals/corr/abs-2509-16941,NEURIPS2025_5afa9cb1}.

Large-scale training requires interactive environments and a continually refreshed source of tasks. SWE-Gym and R2E-Gym provide training environments for repository tasks, while SWE-smith and automated repository-task generation expand executable training instances~\citep{pmlr-v267-pan25g,jain2025regym,NEURIPS2025_8b86cf5a,pmlr-v267-vergopoulos25a}. SWE-rebench establishes an automated collection and decontamination pipeline, with a later version extending it to multilingual tasks. SWE-Universe and SWE-Next continue to increase the scale and update rate of realistic verifiable environments~\citep{badertdinov2025swerebenchautomatedpipelinetask,badertdinov2026swerebenchv2languageagnosticswe,chen2026sweuniversescalerealworldverifiable,liang2026swe}. CoderForge-Preview and Open-SWE-Traces complement this ecosystem with open training data and distillation from long trajectories~\citep{CoderForge2026,DBLP:journals/corr/abs-2606-16038}.

As tasks grow longer, training signals must cover more intermediate states. SWE-RL applies reinforcement learning directly to software-evolution tasks, Agent-RLVR combines environment outcomes with process guidance, and long-context multi-turn training handles dependencies across interactions~\citep{NEURIPS2025_7107d4d2,da2025agentrlvrtrainingsoftwareengineering,golubev2025traininglongcontextmultiturnsoftware}. ReVeal lets coding agents update their behavior through self-verification, while OctoBench separately examines instruction following under repository scaffolding~\citep{jin2026reveal,ding-etal-2026-octobench}. Terminal-Bench extends tool use to general command-line tasks~\citep{merrill2026terminalbench}. Each of these settings requires the system to assess progress before a trajectory is complete.

Tests in repository benchmarks also require continued auditing. UTBoost strengthens the unit tests in SWE-bench, Otter generates patch tests from issue descriptions, and SWE-ABS uses adversarial augmentation to detect when test-based benchmarks overestimate success~\citep{yu-etal-2025-utboost,pmlr-v267-ahmed25b,yu2026sweabsadversarialbenchmarkstrengthening}. These efforts improve the reliability of final evaluation, while \methodname{} provides learned feedback that can be queried repeatedly for candidates and intermediate states.

\subsection{Real defects, code reliability, and score calibration}
\label{app:related-defects}

Real-defect datasets provide error distributions distinct from synthetic perturbations. Defects4J, ManyBugs, BugsInPy, and TrickyBugs collect defects in Java, C, Python, and boundary cases that may remain hidden after conventional testing, respectively~\citep{10.1145/2610384.2628055,7153570,10.1145/3368089.3417943,10.1145/3643991.3644870}. Empirical studies of code generated by language models also compare defect types, maintainability, and reliability, showing that naturally generated errors differ from random syntactic corruption~\citep{DBLP:journals/ese/TambonDNKDA25,DBLP:conf/esem/MolisonMMSA25}. We supervise regions with code changes around real repairs, so region labels come from locations actually modified by a successful repair.

Calibration maps model scores to empirical correctness, while abstention lets a system defer low-confidence judgments~\citep{pmlr-v70-guo17a,feng-etal-2024-dont}. \methodname{} uses label margins for continuous ranking and normalized PASS-label scores for repository-policy rewards. Classification reads the discrete verdict, while repeated candidate comparisons use generative utility.

\section{Prediction from Partial Interaction Records}
\label{app:partial-interaction}

This study asks a separate question from current-state verification: whether the visible prefix of a recorded repository interaction predicts the final outcome of its continuation. The CoderForge collection contains 477 trajectories from 12 repositories~\citep{CoderForge2026}. We truncate each trajectory at 30\%, 60\%, and 90\% of its length, retain the task description, edits, commands, and tool feedback visible at that point, and use the final recorded outcome as the label.

\begin{figure}[H]
  \centering
  \includegraphics[width=.88\textwidth]{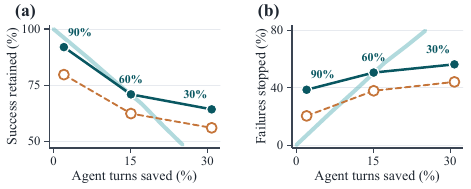}
  \caption{Offline continuation analysis. (a) Retained successful trajectories; (b) stopped failed trajectories. Filled points use 9B \methodname{} and open points use random stopping at the same rate; light curves vary the voting threshold at 60\% depth.}
  \label{fig:prefix-process-reward}
\end{figure}

AUPVC is the normalized trapezoidal area of ROC AUC over the three prefix depths, while EBA is the same summary of the expected balanced accuracy defined above. The 9B \methodname{} obtains AUPVC $.6307$ versus $.5630$ for the size-matched base and EBA $.6270$ versus $.5655$. At 60\% depth, \methodname{} reaches AUC $.6277$, compared with $.5439$ for the base model at 90\%, indicating stronger prediction from an earlier partial record. At 90\%, \methodname{} rejects $.2892$ of failed trajectories and retains $.9583$ of successful trajectories, compared with $.0843$ and $.9792$ for the base model.

We also apply the prefix scores in an offline continuation-budget analysis. At matched stopping rates, \methodname{} retains more successful trajectories and stops more failed trajectories than random stopping (Figure~\ref{fig:prefix-process-reward}). This analysis operates on recorded trajectories and does not alter their continuations.

\end{document}